\documentclass[12pt]{article}
\newcommand{\methodname}{SoftSkill}

\usepackage{newtxtext,newtxmath}
\usepackage{graphicx}
\usepackage{caption}
\usepackage{multirow}
\usepackage{pdfpages}
\usepackage{longtable}
\usepackage{tabularray}
\usepackage{graphicx,longtable}
\usepackage{booktabs} 
\usepackage[letterpaper,margin=1in]{geometry}

\renewenvironment{abstract}
	{\quotation}
	{\endquotation}

\date{}

\makeatletter
\renewcommand{\fnum@table}{\textbf{Table \thetable}}
\makeatother

\usepackage{scicite}

\usepackage{url}
\usepackage[hidelinks,bookmarks=false,hypertexnames=false]{hyperref}

\def\scititle{
Unlocking reliable dexterous manipulation from real-world online learning through a soft hand
}

\title{\bfseries \boldmath \scititle}

\author{
	Longyan~Wu$^{1,2,3\dagger}$, Jieji~Ren$^{1,5\dagger}$, Jun~Jiang$^{1}$, Chenghang~Jiang$^{1}$, \and
	Xinyu~Yang$^{1}$, Junxi~Zhou$^{1}$, Ziye~Wang$^{4}$, Bangjun~Wang$^{4}$, Ran~Huang$^{3}$,\and
	Ningbin~Zhang$^{1,5}$, Zhenjie~Yang$^{4}$, Hongyang~Li$^{2,4\ast}$, Guoying~Gu$^{1,5\ast}$\and
	\parbox{0.9\textwidth}{%
		\centering\small
		$^{1}$State Key Laboratory of Mechanical System and Vibration, School of Mechanical Engineering, Shanghai Jiao Tong University, Shanghai, China.\\
		$^{2}$Shanghai Innovation Institute, Shanghai, China.\\
		$^{3}$Fudan University, Shanghai, China.\\
		$^{4}$The University of Hong Kong, Hong Kong SAR, China.\\
        $^{5}$Shanghai Key Laboratory of Intelligent Robotics, Shanghai Jiao Tong University, Shanghai 200240, China.
	}\and
	\small$^\ast$Corresponding authors. Email: guguoying@sjtu.edu.cn; hongyang@hku.hk\and
	\small$^\dagger$These authors contributed equally to this work.
}

\newcounter{suppdata}
\newcommand{\suppdata}[1]{%
  \refstepcounter{suppdata}\label{#1}%
  \paragraph*{Data \thesuppdata.}%
}
\renewcommand{\thesuppdata}{S\arabic{suppdata}}

\begin{document}

\maketitle

\begin{abstract} \bfseries \boldmath

Reliable dexterous manipulation remains challenging given mechanical complexity and the difficulty of learning to coordinate many degrees of freedom with limited demonstration coverage and costly real-world reinforcement learning.
Inspired by the joint synergies and soft-tissue compliance of the human hand, we develop SoftSkill.
A soft hand adaptively accommodates diverse geometries and contact conditions, enabling primitive-based multifinger control. A policy learned from demonstrations guides task execution, while stage-specific reinforcement learning refines critical contact motions.
Primitive-based control required 72\% fewer grasping demonstrations than joint-by-joint control.
Following online adaptation, SoftSkill achieved 100\% grasping success in the original environment (30/30) and six new environments (180/180), remaining robust to physical perturbations. Beyond grasping, SoftSkill reliably completed bookmark-aware page turning (30/30) and safely handled dynamic interactions with water during ingredient rinsing.
Project resources are available at \url{https://opendrivelab.com/SoftSkill}.
\end{abstract}

Enabling robotic hands to perform real-world tasks reliably and with human-like capabilities has been a central goal of research in dexterous manipulation~\cite{billard2019trends}. Recent advances have largely focused on controlling multi-fingered robotic hands with more degrees of freedom while developing perception and learning methods to coordinate them. Examples include recurrent reinforcement learning for the 24-DoF Shadow Hand~\cite{andrychowicz2020dexterous}, control with force and tactile feedback for the 22-DoF Sharpa Wave~\cite{tang2026modevla}, and vision--language--action learning for the 20-DoF Wuji Hand~\cite{zhang2026unidex}. However, additional degrees of freedom expand the hand’s motion capabilities while increasing the demands of mechanical integration and the difficulty of learning multifinger coordination~\cite{bicchi2000hands}. During contact, variations in object geometry, relative pose and contact state further complicate the motions and interactions that a policy must handle~\cite{mahler2017dexnet,yoo2025kinesoft,ye2026visual}. 

Vision–language–action (VLA) models provide broad visual–semantic priors that can be adapted to manipulation tasks through demonstrations~\cite{zitkovich2023rt2}. However, finite demonstration datasets cannot fully capture the diversity of objects, environments and contact dynamics encountered in real-world deployment~\cite{kim2025openvla}. These policies may therefore struggle under unfamiliar conditions, requiring substantial new demonstration data and repeated rounds of fine-tuning—a costly and labour-intensive process. Reinforcement learning (RL) offers a complementary route by enabling policies to adapt through real-world interaction~\cite{gupta2016learning,lei2026performant}. However, real-world RL is constrained by physical interaction cost and the difficulty of exploring complex action spaces~\cite{kober2013reinforcement,luo2025hilserl}.

The human hand inspires managing this complexity through coordinated joint motion and compliant soft tissues~\cite{bicchi2011synergies}. Despite its many degrees of freedom, changes in joint posture are strongly correlated, with a small number of synergies capturing much of the variation in overall hand shape~\cite{santello1998postural}. In robotic hands, organizing multifinger motion into reusable coordinated actions can reduce control variables~\cite{catalano2014softhand,gilday2025embodied}. However, applying the same synergy command to different objects requires the hand to adopt configurations suited to their geometry and contact conditions. 
Compliant materials and structures can accommodate these differences through contact deformation~\cite{shintake2018grippers,gu2023neuroprosthetic,lin2026craft}, providing a mechanical basis for simplified control~\cite{deimel2016compliant,becker2026ten}.
Previous work on soft synergies demonstrated the feasibility of combining compliance with simplified actuation~\cite{zhang2026daily}.

Here, we present \methodname{}, a new manipulation framework integrating mechanical compliance, primitive-based control and stage-specific online reinforcement learning (\textbf{Fig.~\ref{fig:overview}}). The intrinsic compliance of a soft pneumatic hand accommodates variations in object geometry and contact conditions, enabling reusable motion primitives to simplify multifinger coordination. 
Within this reduced action space, a vision–language–action policy provides reference actions throughout the task. A learned stage predictor enables rapid execution during approach and transfer and slower, RL-guided refinement during critical contact stages, concentrating real-world exploration where precise adjustments are most needed.
Primitive-based control reduces demonstration requirements for multi-object grasping by 72\% compared with joint-by-joint control.
SoftSkill achieves 100\% grasping success in the original environment (30/30) and across six new environments following online adaptation (180/180), while remaining robust to human-induced perturbations.
Beyond grasping, our framework demonstrates long-horizon real-world manipulation by reliably completing bookmark-aware page turning (30/30 success) and safely handling dynamic interactions with water during ingredient rinsing.
It further demonstrates zero-shot generalization to unseen objects, bookmarks and ingredients.
These results demonstrate how mechanical compliance and online learning turn reusable motion primitives into reliable skills with fewer control variables and less demonstration data.
\subsection*{Framework for adaptive dexterous manipulation}
\begin{figure} %
	\centering
	\includegraphics[width=\textwidth]{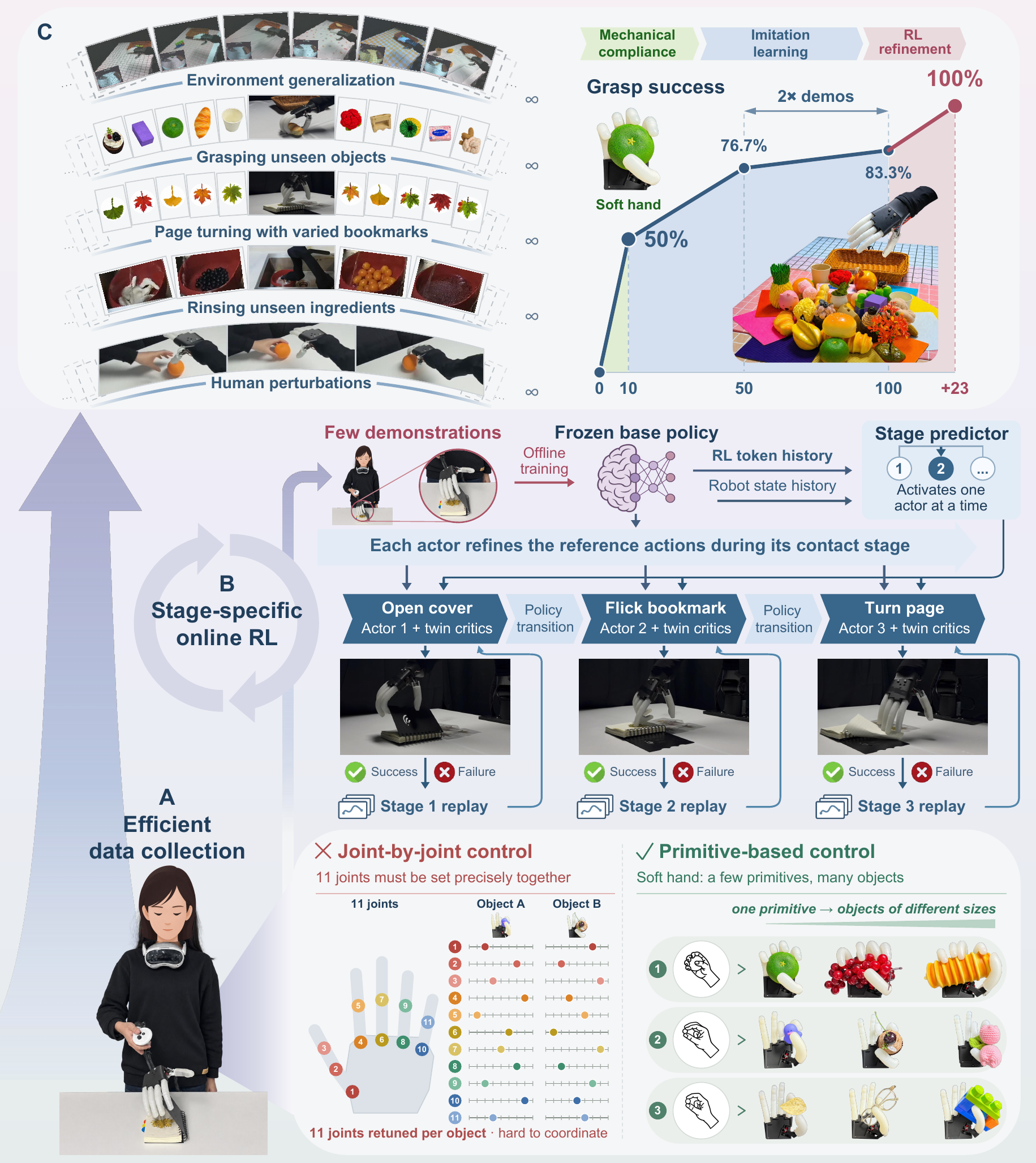} %
	\caption{\textbf{Overview of \methodname.}
A new framework that combines soft morphological adaptation with stage-specific online reinforcement learning. \textbf{(A)} Passive compliance and reusable motion primitives simplify dexterous control and demonstration collection. \textbf{(B)} Stage-specific RL refines actions from a frozen VLA policy through real-world interaction. \textbf{(C)} SoftSkill achieves 100\% grasping success, adapts to new environments and human perturbations.}
	\label{fig:overview} %
\end{figure}

Soft-finger deformation accommodates local differences in geometry and alignment, while reusable motion primitives reduce the dimensionality of hand control through predefined multifinger coordination (\textbf{Fig.~\ref{fig:overview}A}). A demonstration-trained vision–language–action policy generates reference motions and motion primitive commands, and a temporal stage predictor determines when to activate a reinforcement learning (RL) policy for targeted refinement (\textbf{Fig.~\ref{fig:overview}B}).

We establish the VLA policy by adapting $\pi_{0.5}$~\cite{black2025pi05} to each task using demonstrations collected through SoftUMI, a handheld interface we developed based on the Universal Manipulation Interface (UMI) framework~\cite{chi2024umi,xu2025dexumi,tao2025dexwild}.
Given third-person and wrist RGB images, task instructions and the robot state, the policy predicts reference action sequences comprising arm motions and motion primitive commands. The arm motions guide the hand towards the target, while motion primitive commands invoke predefined multifinger actuation patterns. An RL-token encoder~\cite{xu2026rltoken} compresses the VLA’s internal visual–language features into compact representations for stage prediction and reinforcement learning. During online adaptation, the VLA and the representation module remain frozen, while lightweight policy and value networks are updated using real-world interaction data.

To focus online adaptation on critical manipulation stages, we use a temporal stage predictor that tracks task progress from current and past RL tokens and robot states.  The robot follows VLA reference actions outside these stages and activates the corresponding RL policy within them.  The RL policy takes the RL token, robot state and VLA reference action chunk as inputs to refine execution. 
Primitive-based control enables online learning with sparse outcome-based rewards across objects and task stages, reducing the need to design separate rewards for individual finger motions or contact configurations.
For long-horizon tasks, each critical stage has its own policy and critics~\cite{fujimoto2018addressing}, updated using only the replay data from that stage.
Through real-world interaction, SoftSkill improves grasping reliability, adapts to new environments and remains robust to human-induced perturbations (\textbf{Fig.~\ref{fig:overview}C}).

\subsection*{Soft hand design and integration}
We developed a five-fingered pneumatic hand that combines adaptive contact, versatile finger actuation and load-bearing support with modular maintainability, providing a physical basis for primitive-based manipulation and repeated real-world exploration (\textbf{Fig.~\ref{fig:hardware}}).

Independently actuated finger segments and a motor-driven thumb base allow finger curvature and thumb orientation to be adjusted separately for different motions.
The index, middle, ring and little fingers each contain two independently pressurized chambers that drive proximal and distal bending, respectively~\cite{zhang2025palm}. The proximal segment corresponds to the human proximal phalanx, while the distal segment spans the middle and distal phalanges (\textbf{Fig.~\ref{fig:hardware}A and fig.~\ref{fig:softfinger}A}).
To guide finger bending and provide support under load, we incorporated a 0.1-mm-thick 65Mn spring-steel strain-limiting layer along the underside of the pneumatic chambers. During inflation, the layer restricts longitudinal extension on that side, causing the finger to bend towards it~\cite{zhao2016opto}. The spring-steel layer enhances load-bearing capacity while preserving compliance.
The thumb combines a single-chamber bending actuator with two servo motors arranged in series at its base, with mutually orthogonal rotation axes.
Active finger bending and thumb rotation provide a broad fingertip workspace, while passive deformation allows the fingers to conform to diverse object geometries (\textbf{Fig.~\ref{fig:hardware}B}).

To enable portable demonstration collection, we integrated nine air pumps, nine solenoid valves and three stacked control boards into a compact \(12 \times 12 \times 10~\mathrm{cm}\) module carried in a backpack. Each control board operates three pump–valve pairs, providing nine independent pneumatic channels across the hand. Coordinated switching of the pumps and valves allows each chamber to be independently inflated, vented or held at pressure, enabling coordinated multifinger actuation (\textbf{Fig.~\ref{fig:hardware}C}).
Together, these mechanisms yield 9 pneumatic bending degrees of freedom and 2 motor-driven rotational degrees of freedom (\textbf{Fig.~\ref{fig:hardware}D}). 
During online exploration, the fingers deform elastically upon contact, making manipulation more tolerant of positioning errors~\cite{hao2018soft}. We designed modular finger mounts that allow damaged fingers to be replaced independently (\textbf{Fig.~\ref{fig:hardware}E}), limiting repairs to the affected component and reducing interruptions to training.

Mechanical characterization showed that increasing pressure from 0 to 300 kPa raised the active output force of a dual-chamber finger from 0 to 9.24 N (\textbf{Fig.~\ref{fig:hardware}F}) and the fingertip blocked force of the soft thumb from 0 to 4.8 N (\textbf{Fig.~\ref{fig:hardware}G}).
The hand maintained an enveloping grasp on a 5.5-kg payload during lifting, demonstrating substantial load support alongside compliant shape adaptation (\textbf{Fig.~\ref{fig:hardware}G}). 
This load is comparable to the reported payload of 5~kg for both the Shadow Dexterous Hand and the Allegro Hand~\cite{puente2019virtualization}.

The hand is mounted on a six-degree-of-freedom PiPER arm (AgileX Robotics), with third-person and wrist cameras providing visual guidance (\textbf{Fig.~\ref{fig:hardware}H}).
We further demonstrate how visual guidance and mechanical compliance work together to support gentle physical interaction with humans. During a birthday celebration, the robot places a party hat on a participant’s head and gently dabs cream onto the tip of their nose (\textbf{fig.~\ref{fig:trajectory}D}). In a human--robot handshake, the robot and the participant touch palms, tap the backs of their hands together and finish with a fist bump (\textbf{fig.~\ref{fig:trajectory}E}).

\subsection*{Primitive-based control improves demonstration and learning efficiency}
Building on the hand’s mechanical adaptability, we organize multifinger actuation into a set of reusable motion primitives.
The low-level controller maps each primitive identifier to predefined actuation parameters, including target angles for the two thumb-base servomotors and inflation and deflation durations for the nine pneumatic channels (\textbf{Tables~\ref{tab:supp-valve-pairs} and~\ref{tab:supp-pneumatic-commands}}). This reduces the hand-control representation from 11 independently controlled actuation variables to a single motion primitive command. 
Passive finger deformation accommodates differences in object geometry~\cite{zhou2025dexco}, allowing coordinated actions to be reused across objects (\textbf{Fig.~\ref{fig:userstudy}A}).

We compare demonstration efficiency and user experience across the two control interfaces using the same UMI-based framework (\textbf{Fig.~\ref{fig:userstudy}B}).
The primitive-based interface uses a VR controller to select predefined multifinger actions, whereas the joint-by-joint interface maps finger movements recorded by a Manus glove to individual actuator commands.
Across adaptive grasping, ingredient rinsing and bookmark-aware page turning, primitive-based control reduces total demonstration collection time by 77.2\% on average (\textbf{Fig.~\ref{fig:userstudy}C}). Much of this reduction results from shorter preparation times and the elimination of glove calibration. Even when preparation and calibration are excluded, primitive-based control reduces demonstration time by 36.2\% on average.
Primitive-based control also improves manipulation stability, with fewer slips recorded during adaptive grasping and bookmark-aware page turning (\textbf{Fig.~\ref{fig:userstudy}D}).
It also receives higher user ratings across all eight criteria (\textbf{Fig.~\ref{fig:userstudy}E}). In particular, 90\% of participants give the highest rating for ease of learning and setup simplicity, compared with 20\% and 10\%, respectively, for joint-by-joint control. All participants give the highest rating for reduced precision demands, and 80\% do so for movement consistency.

We next investigate whether simplifying hand control also improves downstream policy learning. For each task, we train both policies using the same number of demonstrations, VLA architecture and training settings, and evaluate each configuration over 30 trials.
The page-turning task requires the policy to learn hand-action timing and coordination with arm motion. With 93 demonstrations per method, primitive-based control achieves 80\% success, outperforming joint-by-joint control by 17 percentage points (\textbf{Fig.~\ref{fig:userstudy}F}).
We then extend the evaluation to multi-object grasping, which additionally requires the policy to identify the target and select an appropriate grasping action. We randomly place multiple objects on the tabletop and instruct the robot to grasp the rightmost object and place it in the basket. The test set comprises 15 seen and 15 unseen objects, assessing whether coordinated actions can be reused across diverse objects.
With 100 demonstrations, success rates are 0\% for joint-by-joint control and approximately 43\% for primitive-based control. With 360 demonstrations, the respective rates reach 43.3\% and 86.7\% (\textbf{Fig.~\ref{fig:userstudy}F}). Primitive-based control matches the grasping success rate of joint-by-joint control with 72\% fewer demonstrations. 
With actuator coordination predefined, the policy can focus on motion primitive selection, timing and coordination with arm motion.

\subsection*{Online adaptation improves manipulation reliability}
Imitation learning provides an initial policy for coordinating arm motion and hand actions~\cite{chi2023diffusion,zhao2023learning,black2025pi0,yoo2026softact}. During execution, however, deviations in approach or alignment can prevent these actions from establishing effective contact and completing the task.
To address this limitation, we refine the policy through online reinforcement learning. The actor and critics are updated using real-world interaction data, while the VLA, RL-token encoder and stage predictor remain frozen (\textbf{Fig.~\ref{fig:policy}A}).
The VLA generates reference actions, while the RL-token encoder extracts compact representations from the VLA’s internal features (\textbf{Fig.~\ref{fig:policy}B}). The RL policy refines the reference action chunk based on the RL token and the current robot state (\textbf{Fig.~\ref{fig:policy}C}). The VLA reference actions narrow the action search space, allowing RL to focus on refining critical contact motions~\cite{ma2026value}.

Building on the hand’s compliance and predefined multifinger coordination, we train the RL policy using sparse stage-level success rewards, without separate reward terms for individual finger movements or contact configurations. This reward structure supports adaptation across objects and stages, reducing the manual effort needed to specify and tune dense rewards for each manipulation condition.
Interaction clips from critical manipulation stages are labelled as successful or unsuccessful. Successful clips receive a terminal reward of 1, with 0 reward at all other steps and throughout unsuccessful clips. Chunk-level temporal-difference updates propagate terminal rewards to earlier state–action chunks, guiding policy improvement throughout each stage~\cite{li2025reinforcement}.

To assess how online adaptation improves grasping reliability across objects of varying shapes, sizes and materials, we randomly position an object on the tabletop at the start of each trial (\textbf{fig.~\ref{fig:trajectory}A}).
With only 10 demonstrations, the VLA policy achieves 50\% success, supported by the hand’s passive compliance, which accommodates object geometry and contact variations. However, doubling the demonstration count from 50 to 100 increases success only from 76.7\% to 83.3\% (\textbf{Fig.~\ref{fig:experiment}B}), indicating diminishing gains from additional demonstrations over the tested range, consistent with prior findings~\cite{lin2025scaling}.
With just 23 additional online interaction clips, grasping success reaches 100\% (30/30) without requiring another round of demonstration collection.

\subsection*{Multi-stage control for long-horizon manipulation}
In long-horizon manipulation, each operation changes the conditions for the next. Success therefore depends on reliable execution of each stage and well-timed transitions between stages. We examine this capability in two real-world tasks. In ingredient rinsing, the robot turns the tap on and off to add water, stirs the rice and drains the rinse water (\textbf{fig.~\ref{fig:trajectory}B}). In bookmark-aware page turning, the robot opens the book, removes the bookmark and turns a single page (\textbf{fig.~\ref{fig:trajectory}C}).

The temporal stage predictor distinguishes the critical stages and intervening transitions using current and past RL tokens and robot states (\textbf{Fig.~\ref{fig:policy}C}). The temporal context helps distinguish visually similar states at different stages of the task~\cite{shi2026memoryvla}. A transition is triggered only when consecutive predictions agree on the next stage in the prescribed sequence.
During execution, the stage predictor automatically selects the appropriate RL policy, while VLA reference actions handle the motions between critical stages. Success or failure labels are used for learning and are not required for transitions to the next stage.

Within each task, the stages share the task-adapted VLA and RL-token encoder but have independent RL policies and critics, updated only from their corresponding interaction data (\textbf{Fig.~\ref{fig:policy}A}). Each stage is evaluated by its own outcome. Successful stages can therefore contribute training experience even when a later failure prevents completion of the full task. Updating one stage also preserves the learned parameters of the others, supporting targeted improvement without retraining every component of the task.

Stage predictions also regulate execution speed to balance efficiency and reliability. The soft hand’s mechanical compliance allows the robot to approach and transfer objects rapidly while accommodating positioning errors. During critical contact stages, the robot slows down to allow finer motion adjustments.

In the long-horizon task evaluations, online adaptation increases success from 80\% to 100\% for three-stage page turning and from 53.3\% to 93.3\% for four-stage ingredient rinsing, an average improvement of 30 percentage points (\textbf{Fig.~\ref{fig:experiment}A}).

\subsection*{Adaptation and generalization under changing conditions}
We evaluate SoftSkill’s performance in new environments, robustness to physical perturbations and zero-shot generalization to unseen objects (\textbf{Fig.~\ref{fig:overview}C}).
The six new environments differ in surface pattern, material or flatness (\textbf{Fig.~\ref{fig:experiment}C}).
For the policy trained through supervised fine-tuning (SFT) on 100 demonstrations, success falls from 83.3\% in the original environment to an average of approximately 42.8\% across the new conditions. After adding an average of 17.3 online interaction clips per environment, the policy achieves 100\% grasping success, with 30/30 successful trials in each of the six conditions and 180/180 overall (\textbf{Fig.~\ref{fig:experiment}C}). This recovery shows that online reinforcement learning can restore reliable operation after deployment conditions change, without requiring demonstrations to be collected from scratch for each environment.
We evaluate our framework under physical perturbations by introducing human-applied object displacements during task execution.
Our policy achieves 93.3\% grasping success, compared with 0\% for the SFT policy (\textbf{Fig.~\ref{fig:experiment}D}).
Manipulation skills developed through real-world interaction also transfer directly to new objects (\textbf{Fig.~\ref{fig:experiment}E}). The learned policies successfully grasp 23 unseen objects in the adaptive grasping task, perform bookmark-aware page turning with 29 unseen bookmarks and rinse 4 types of ingredients without additional object-specific demonstrations or parameter updates.

\subsection*{Discussion}
We developed a manipulation framework that combines mechanical compliance, primitive-based coordination and stage-specific online learning to improve reliability, demonstration efficiency and robustness in real-world tasks.
In multi-object grasping, primitive-based control matched the success rate of joint-by-joint control with only 28\% as many demonstrations.
Online adaptation subsequently achieved 100\% grasping success across the evaluated seen and unseen objects.
Stage-specific online adaptation improved the reliability of long-horizon tasks, achieving success rates of 100\% for bookmark-aware page turning and 93.3\% for ingredient rinsing.
Across six new environments, SoftSkill improved mean grasping success from 43\% to 100\% (180/180) with just 15--20 additional interaction clips per environment.
Under human-induced perturbations, grasping success reached 93.3\%, compared with 0\% for the SFT policy.
\methodname{} also successfully grasped 23 unseen objects, performed bookmark-aware page turning with 29 unseen bookmarks and rinsed 4 types of ingredients without object-specific training.   

The framework offers a route towards reliable manipulation by learning from sustained physical interaction, enabled by a compliant soft-hand interface with low-complexity control.
The UMI-based handheld interface could also support low-cost, large-scale data collection in the wild and cross-embodiment transfer of demonstrations.
Building on the concept of physical intelligence~\cite{milana2025physical,chen2025advancing}, this work points to a general design principle for embodied dexterous manipulation: rather than resolving all complexity through additional degrees of freedom, larger demonstration datasets, or hand-crafted dense rewards, physical compliance, small sets of motion primitives, and stage-specific online adaptation can share the burden of achieving reliable behaviour.

The current system still has several limitations. Our motion primitives require further extension to support manipulation tasks that involve continuous contact adjustments, such as in-hand rotation and repositioning.   Introducing continuously adjustable motion primitive parameters could enable finer control over finger motion while preserving multi-finger coordination. In addition, task resets during real-world training still rely on human intervention. Integrating object-state perception, autonomous resetting, and failure recovery could further reduce human involvement in long-term training and deployment.

\clearpage

\clearpage
\begingroup
    \refstepcounter{figure}\label{fig:hardware}
    \addcontentsline{lof}{figure}{\protect\numberline{\thefigure}Soft-hand hardware and mechanical characterization.}
    {\centering
    \includegraphics[width=\textwidth,height=\textheight,keepaspectratio]{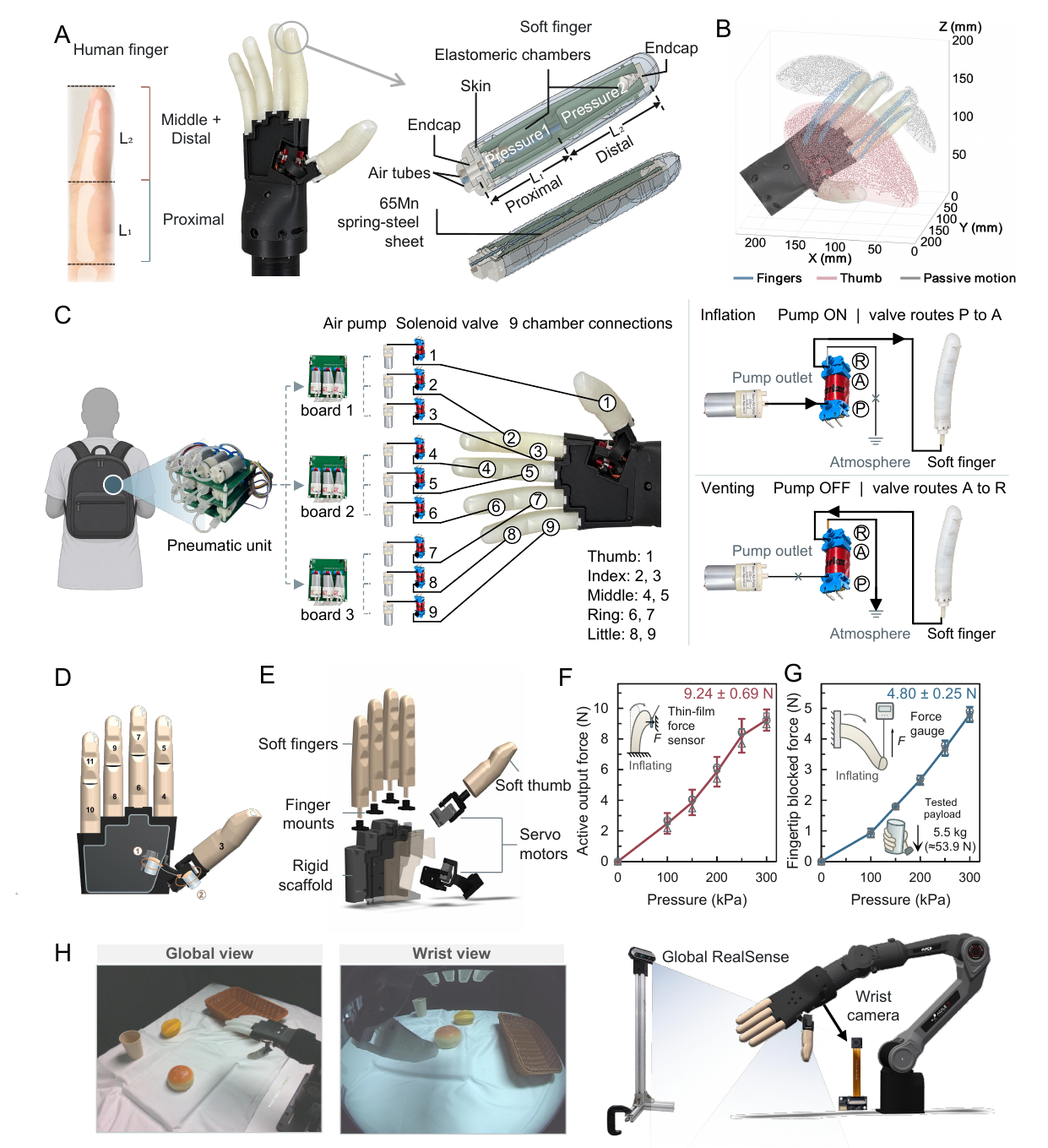}
    \par}
    \vspace{\abovecaptionskip}
    \noindent\textbf{Fig.~\thefigure.} \textbf{Soft-hand hardware and mechanical characterization.}
    \textbf{(A)} Layered soft-finger structure and anatomical inspiration.
    \textbf{(B)} Fingertip workspace.
    \textbf{(C)} Nine-channel pneumatic control architecture and inflation and venting paths.
    \textbf{(D)} Assembled soft hand.
    \textbf{(E)} Exploded view of the hand assembly.
    \textbf{(F)} Active output force of a dual-chamber finger under equal pressure in both chambers.
    \textbf{(G)} Fingertip blocked force of the soft thumb, with an inset showing the 5.5-kg load-lifting demonstration.
In \textbf{(F)} and \textbf{(G)}, different marker shapes represent individual finger specimens ($n=3$), solid lines indicate means, and error bars denote 95\% confidence intervals. Values at 300~kPa are reported as means $\pm$ the half-widths of the 95\% confidence intervals.
    \textbf{(H)} Arm--hand integration and third-person and wrist camera views.\par
\endgroup
\clearpage

\clearpage
\begingroup
    \refstepcounter{figure}\label{fig:userstudy}
    \addcontentsline{lof}{figure}{\protect\numberline{\thefigure}Reusable motion primitives improve demonstration efficiency.}
    {\centering
    \includegraphics[width=\textwidth,height=0.8\textheight,keepaspectratio]{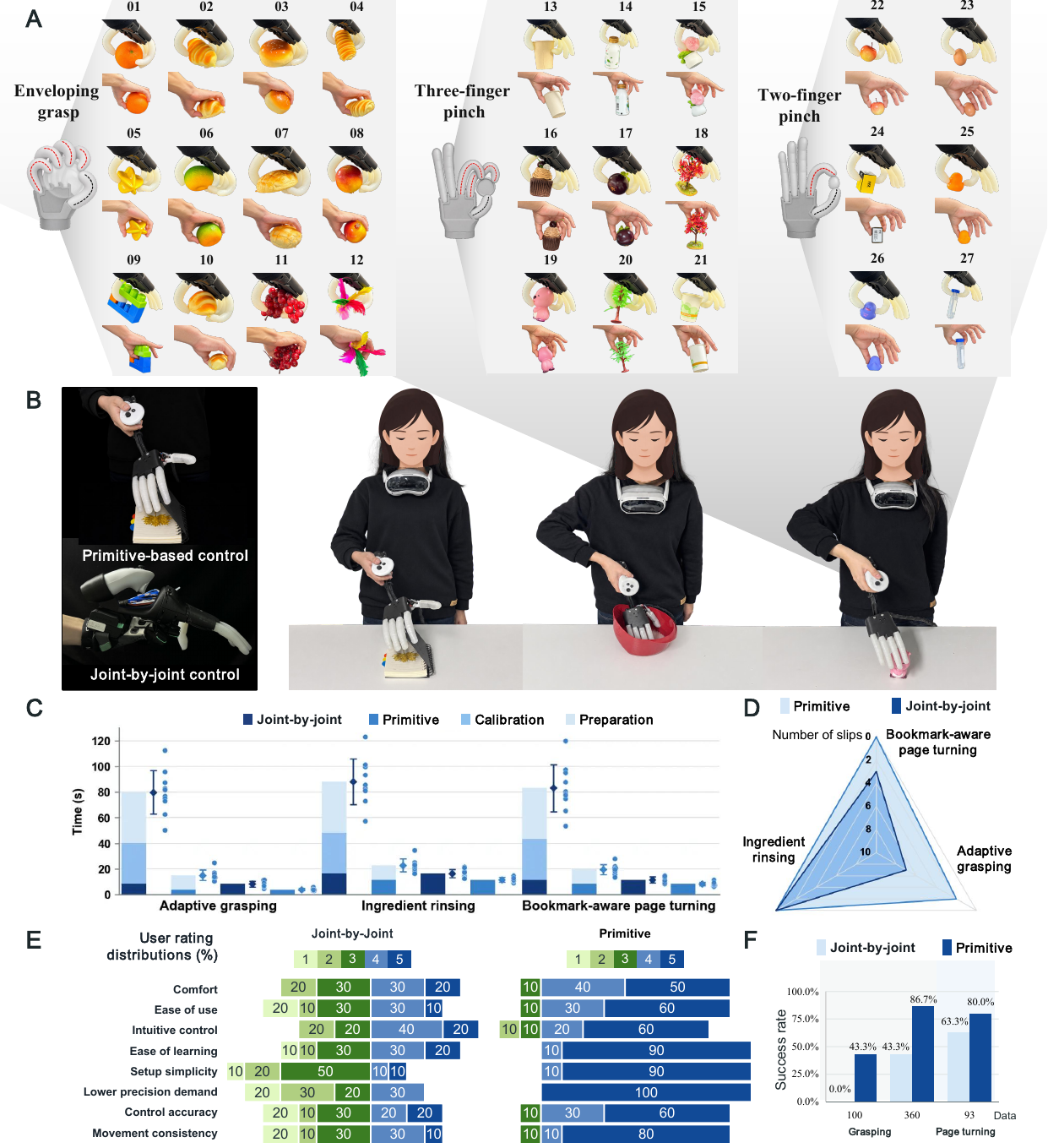}
    \par}
    \vspace{\abovecaptionskip}
    \noindent\textbf{Fig.~\thefigure.} \textbf{Reusable motion primitives improve demonstration efficiency.}
    \textbf{(A)} Passive compliance enables the same motion primitives to be reused across objects of varying shapes and sizes.
    \textbf{(B)} Primitive-based and joint-by-joint control interfaces.
    \textbf{(C)} Primitive-based control enables faster demonstration collection across all three tasks. For each task, the first two bars show total collection time, and the last two show execution time alone. Dots represent individual participants ($n=10$), diamonds indicate means, and error bars denote $\pm$1 SD.
    \textbf{(D)} Primitive-based control improves grasp stability and reduces object slippage.
\textbf{(E)} Users rate primitive-based control more favourably across all eight criteria.
\textbf{(F)} Primitive-based control achieves higher success rates with fewer demonstrations.\par
\endgroup
\clearpage

\begin{figure} %
	\centering
	\includegraphics[width=\textwidth]{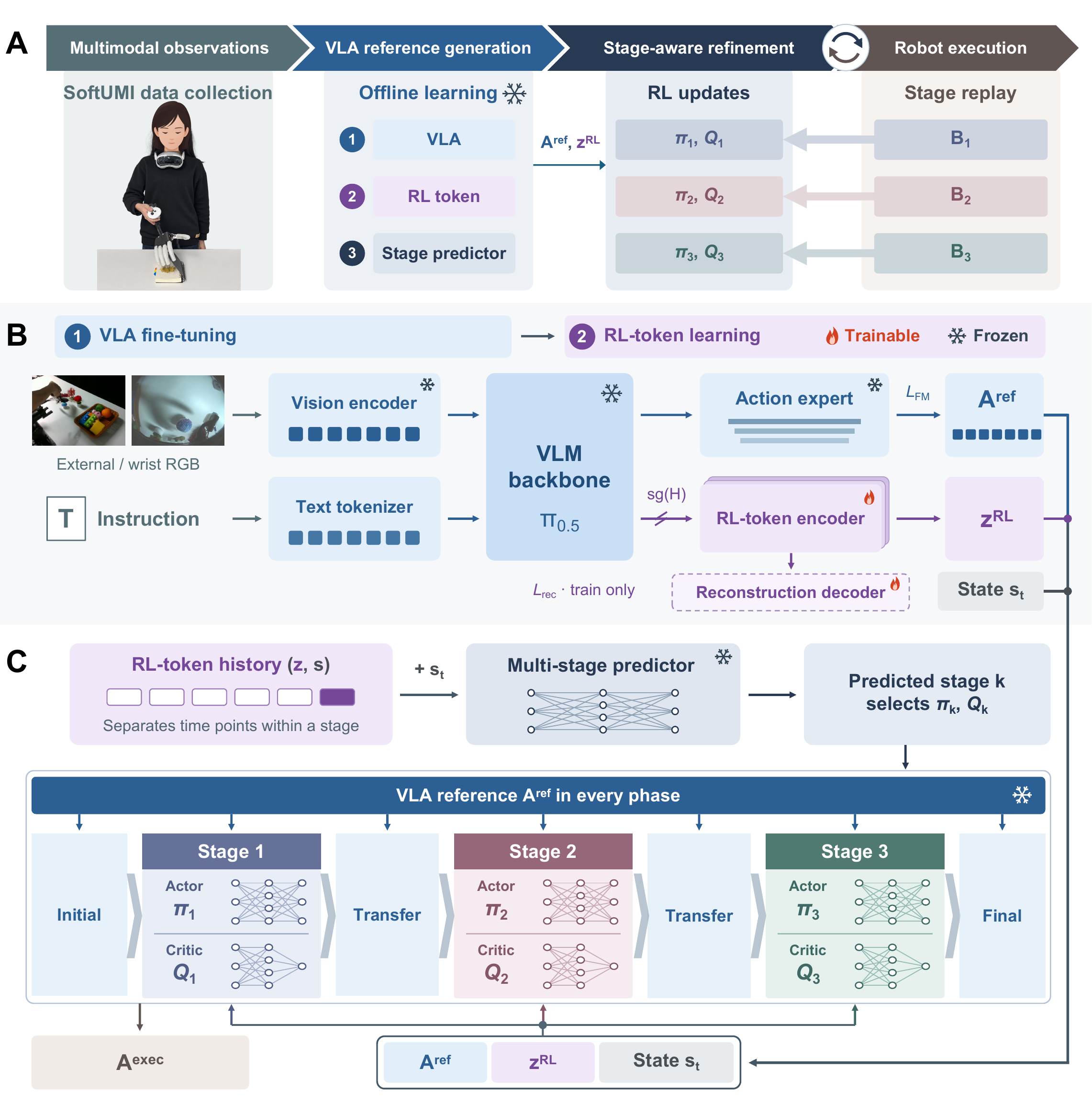} %

\caption{
\textbf{Overview of the stage-aware online reinforcement learning framework.}
(\textbf{A}) The VLA, RL-token encoder, and stage predictor are trained sequentially offline and remain frozen during online RL. Stage-specific actors and critics are updated through repeated real-world interaction.
(\textbf{B}) The VLA generates reference actions, while an RL-token encoder learns a compact representation from frozen VLA features.
(\textbf{C}) The temporal stage predictor uses RL-token and robot-state histories to activate stage-specific policies that refine VLA reference actions during critical contact stages.
}
	\label{fig:policy} %
\end{figure}

\clearpage
\begingroup
    \refstepcounter{figure}\label{fig:experiment} %
    \addcontentsline{lof}{figure}{\protect\numberline{\thefigure}Real-world manipulation performance of SoftSkill.}
    {\centering
	\includegraphics[width=0.95\textwidth]{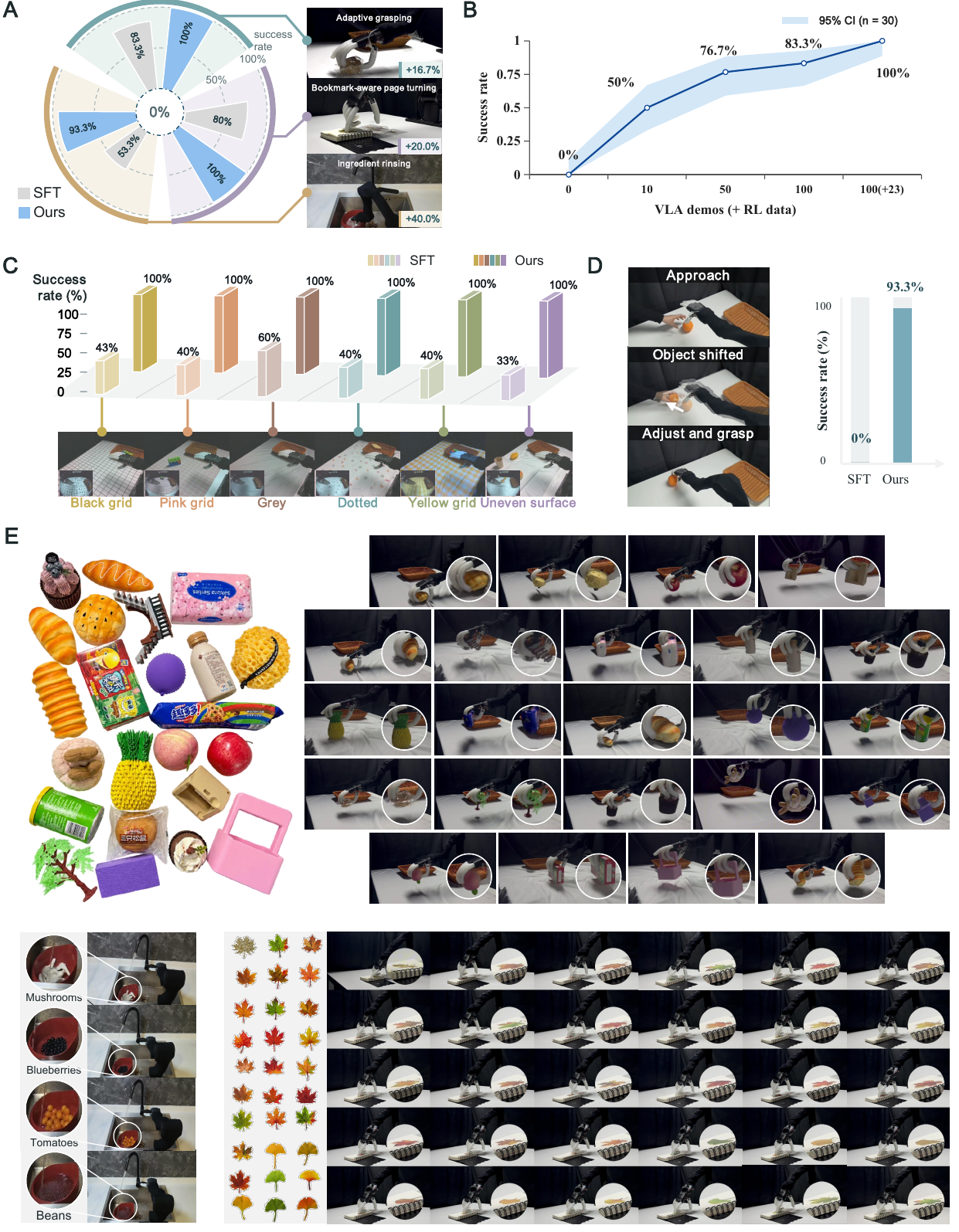} %
    \par}
    \vspace{\abovecaptionskip}
    \noindent\textbf{Fig.~\thefigure.} \textbf{Real-world manipulation performance of SoftSkill.}
(\textbf{A}) Performance improvements across three manipulation tasks.
(\textbf{B}) Grasping success rates with increasing demonstration counts and subsequent online adaptation. Circles indicate observed success rates (\(n=30\) trials per condition), and the shaded region denotes 95\% Wilson confidence intervals.
(\textbf{C}) Online adaptation to new environments.
(\textbf{D}) Robustness to object displacement during execution.
(\textbf{E}) 
Zero-shot generalization to 23 unseen objects in adaptive grasping, 4 unseen ingredient categories in rinsing, and 29 unseen bookmarks in page turning.\par
\endgroup
\clearpage

\clearpage

\bibliography{softskill_refs}
\bibliographystyle{softskill_full}

\section*{Acknowledgments}
\paragraph*{Funding:}
This work was supported in part by the National Natural Science Foundation of China under Grants 52625509 and 52505029 and the National Key R\&D Program of China under Grant 2026YFE0108800. It was also partly supported by the Science and Technology Commission of Shanghai Municipality (STCSM) under Grant No. 26640760100.
\paragraph*{Author contributions:}
L.W., J.R., H.L., and G.G. conceived and designed the study. L.W., J.R., J.J., C.J., and J.Z. performed the experiments. L.W., X.Y., Z.W., B.W., R.H., N.Z., and Z.Y. analyzed and interpreted the results. H.L. and G.G. supervised the project. All authors contributed to writing and revising the manuscript.
\paragraph*{Competing interests:}
There are no competing interests to declare.
\paragraph*{Data, code and materials availability:}
Data supporting the findings of this study are provided in the manuscript and supplementary materials (\textbf{tables~\ref{tab:supp-valve-pairs} to~\ref{tab:supp-adaptive-success} and data~\ref{data:raw} to~\ref{data:time}}).
Project resources are available at\\ \url{https://opendrivelab.com/SoftSkill}.
\subsection*{Supplementary materials}
Materials and Methods\\
Figs.~S1 to S2\\
Tables~\ref{tab:supp-valve-pairs} to~\ref{tab:supp-adaptive-success}\\
Movies~S1 to S10\\
Data~\ref{data:raw} to~\ref{data:time}

\newpage

\renewcommand{\thefigure}{S\arabic{figure}}
\renewcommand{\thetable}{S\arabic{table}}
\renewcommand{\theequation}{S\arabic{equation}}
\renewcommand{\thepage}{S\arabic{page}}
\setcounter{figure}{0}
\setcounter{table}{0}
\setcounter{equation}{0}
\setcounter{page}{1} %

\begin{center}
\section*{Supplementary Materials for\\ \scititle}

Longyan~Wu$^{\dagger}$, Jieji~Ren$^{\dagger}$, Jun~Jiang, Chenghang~Jiang,\\
Xinyu~Yang, Junxi~Zhou, Ziye~Wang, Bangjun~Wang, Ran~Huang,\\
Ningbin~Zhang, Zhenjie~Yang, Hongyang~Li$^{\ast}$, Guoying~Gu$^{\ast}$\\
\small$^\ast$Corresponding authors. Email: hongyang@hku.hk; guguoying@sjtu.edu.cn\\
\small$^\dagger$These authors contributed equally to this work.
\end{center}

\subsubsection*{This PDF file includes:}
Materials and Methods\\
Fig.~S1: Design and fabrication of the soft dexterous hand.\\
Fig.~S2: Trajectory visualization.\\
Table~\ref{tab:supp-valve-pairs}: Shared pump--valve mapping for reusable multifinger coordination.\\
Table~\ref{tab:supp-pneumatic-commands}: Actuation sequences for reusable motion primitives.\\
Table~\ref{tab:supp-task-suite}: Overview of real-world tasks and the key challenges.\\
Table~\ref{tab:supp-main-task-success}: Policy success rates (\%) across tasks.\\
Table~\ref{tab:supp-pick-place-variants}: Policy success rates (\%) in six new environments and under human-applied disturbances.\\
Table~\ref{tab:supp-demonstrations-and-corrections}: Time costs of demonstration collection and online RL adaptation.\\
Table~\ref{tab:supp-zero-shot-generalization}: Zero-shot generalization of \methodname{}.\\
Table~\ref{tab:supp-control-success}: Task success rates under joint-by-joint and primitive-based control.\\
Table~\ref{tab:supp-adaptive-success}: Adaptive grasping success rates with increasing demonstrations and online adaptation.

\subsubsection*{Other Supplementary Materials for this manuscript:}
Movie~S1: Overview of \methodname{} and its real-world manipulation capabilities.\\
Movie~S2: Adaptive grasping of seen and unseen objects.\\
Movie~S3: Online adaptation for grasping in six new environments.\\
Movie~S4: Robustness of adaptive grasping to physical perturbation.\\
Movie~S5: Three-stage bookmark-aware page turning.\\
Movie~S6: Zero-shot generalization to unseen bookmarks.\\
Movie~S7: Four-stage ingredient rinsing.\\
Movie~S8: Zero-shot generalization to four unseen ingredient categories.\\
Movie~S9: Birthday celebration with hat placement and cream transfer.\\
Movie~S10: Coordinated hand orientation and timing in a human--robot handshake.\\
Data~\ref{data:raw}: Raw three-dimensional fingertip positions of the soft robotic hand.\\
Data~\ref{data:workspace}: Reconstructed fingertip workspace of the soft robotic hand.\\
Data~\ref{data:force}: Active output force and fingertip blocked force of soft fingers at different input pressures.\\
Data~\ref{data:ratings}: User ratings of joint-by-joint and primitive-based demonstration collection methods.\\
Data~\ref{data:time}: Demonstration times and object slips under joint-by-joint and primitive-based control.
\newpage

\subsection*{Materials and Methods}
\subsubsection*{Robotic platform and soft-hand characterization}
\textbf{Dexterous manipulation platform.}
The platform comprised a six-degree-of-freedom PiPER arm (AgileX Robotics) with a nominal reach of 626~mm and our five-fingered pneumatic soft hand mounted at its end effector. A third-person RealSense D435i camera captured the target object and surrounding workspace. An RGB fisheye camera module (HBVCAM-5M2118 V11; $8.5 \times 8.5$~mm) was embedded in the wrist housing beneath the palm frame, providing a nominal $180^\circ$ field of view of the fingers, target object and nearby manipulation area. Both cameras acquired RGB images at $640 \times 480$ pixels and 30 fps. These images, together with the robot state and task instruction, served as policy inputs at runtime.

\textbf{Electronic control.}
The pneumatic control system comprised three stacked custom control boards, each operating three pumps and three solenoid valves to provide nine independent pneumatic channels, one per chamber. Each board used an STM32F103C8T6 microcontroller and six independently controlled TPS22810DBVT load switches to operate the pumps and valves. The pumps and valves were powered from a common 12 V supply. The host computer sent commands to a master board through a CH340N USB-to-UART interface, and the master forwarded the relevant commands to the other two boards. Each pneumatic channel supported inflation, venting and holding through coordinated pump and valve switching. During inflation, the pump was activated and the valve connected the pump to the chamber while blocking the exhaust path. During venting, the pump was stopped and the valve connected the chamber to the atmosphere while blocking the supply path. During holding, the pump remained off and the exhaust path stayed closed.

\textbf{Motion primitive commands and low-level execution.}
Each motion primitive command invoked a predefined sequence comprising one or more execution steps. Each step specified the pump and valve states and inflation, venting or holding durations for the nine pneumatic channels, together with the target angles of the two thumb-base servomotors. Consecutive repetitions of the same command identifier did not retrigger the sequence. The mapping between pneumatic channels and finger segments is provided in \textbf{Table~\ref{tab:supp-valve-pairs}}, and the complete motion primitive library, including actuation sequences and parameters, is listed in \textbf{Table~\ref{tab:supp-pneumatic-commands}}.

\textbf{Mechanical characterization.}
We measured single-finger output forces and evaluated whole-hand load support. The force tests were performed at selected pressures between 0 and 300~kPa. The fingertip blocked force of the soft thumb was measured using a force gauge (AILIGU; \textbf{Fig.~\ref{fig:hardware}G}). The thumb base was fixed, and the sensing axis was aligned with the direction of fingertip bending to record the force under blocked-tip conditions. The active output force of a dual-chamber finger was measured using a thin-film pressure sensor (RX-S2822, RunesKee) positioned directly beneath the fingertip (\textbf{Fig.~\ref{fig:hardware}F}). The finger base was fixed, and equal pressure was applied to the proximal and distal chambers. The force exerted on the sensor during bending was recorded. Each test used three separate fingers, with one measurement per finger at each pressure. Readings were recorded after stabilization.
Whole-hand load support was evaluated by lifting a 5.5 kg test object held in an enveloping grasp.
In \textbf{Fig.~\ref{fig:hardware}F} and \textbf{Fig.~\ref{fig:hardware}G}, different marker shapes represent individual fingers, solid lines indicate the mean, and error bars denote 95\% confidence intervals.

\subsubsection*{Structure, fabrication and assembly of the soft robotic hand}
\begin{figure} %
	\centering
	\includegraphics[width=\textwidth]{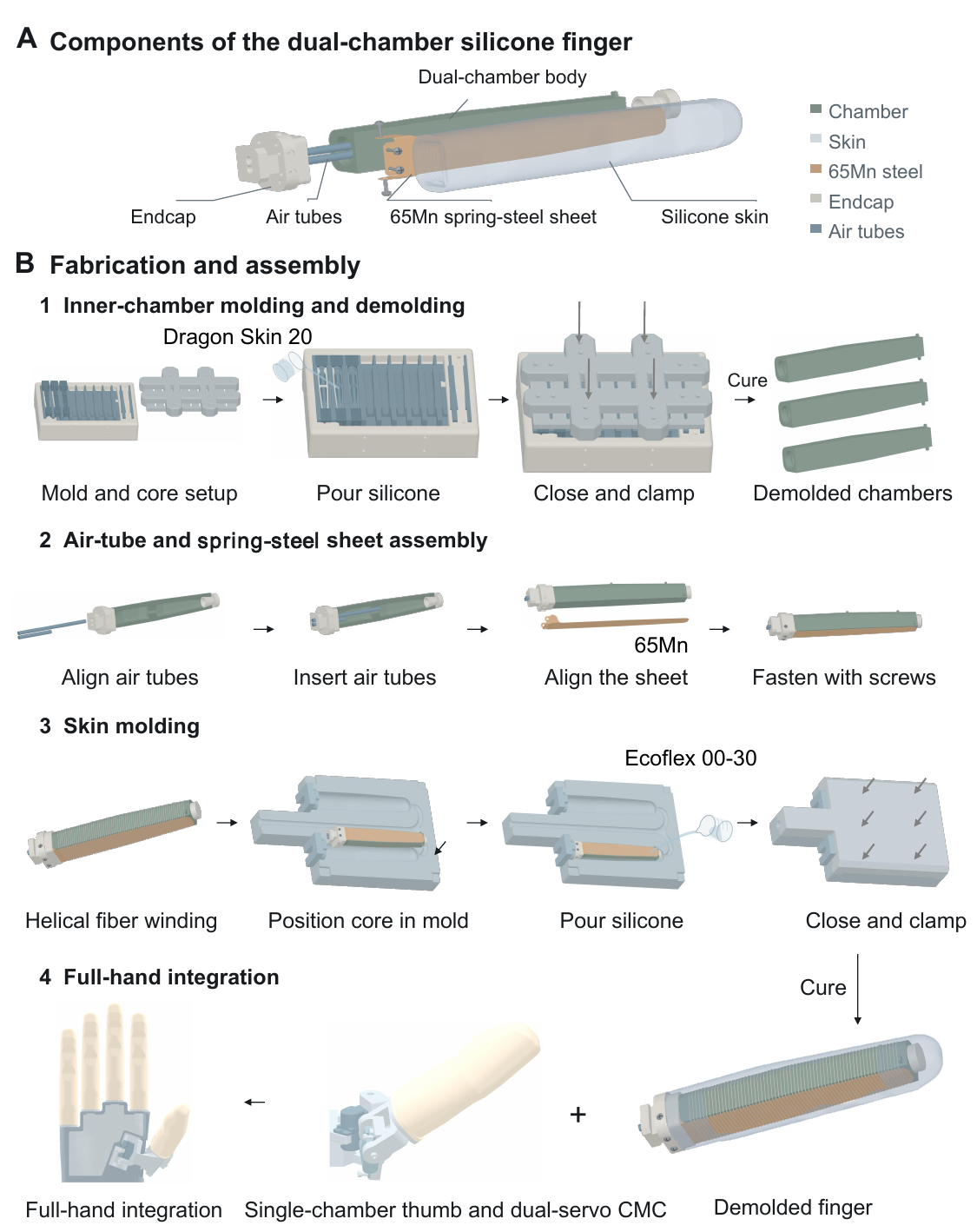} %
	\caption{
\textbf{Design and fabrication of the soft dexterous hand.}
(A) Components of the dual-chamber finger, including the Dragon Skin 20 chamber body and the Ecoflex 00-30 outer skin.
(B) Fabrication and assembly workflow, from chamber molding to full-hand integration.
}
	\label{fig:softfinger} %
\end{figure}

\begin{figure} %
	\centering
	\includegraphics[width=\textwidth]{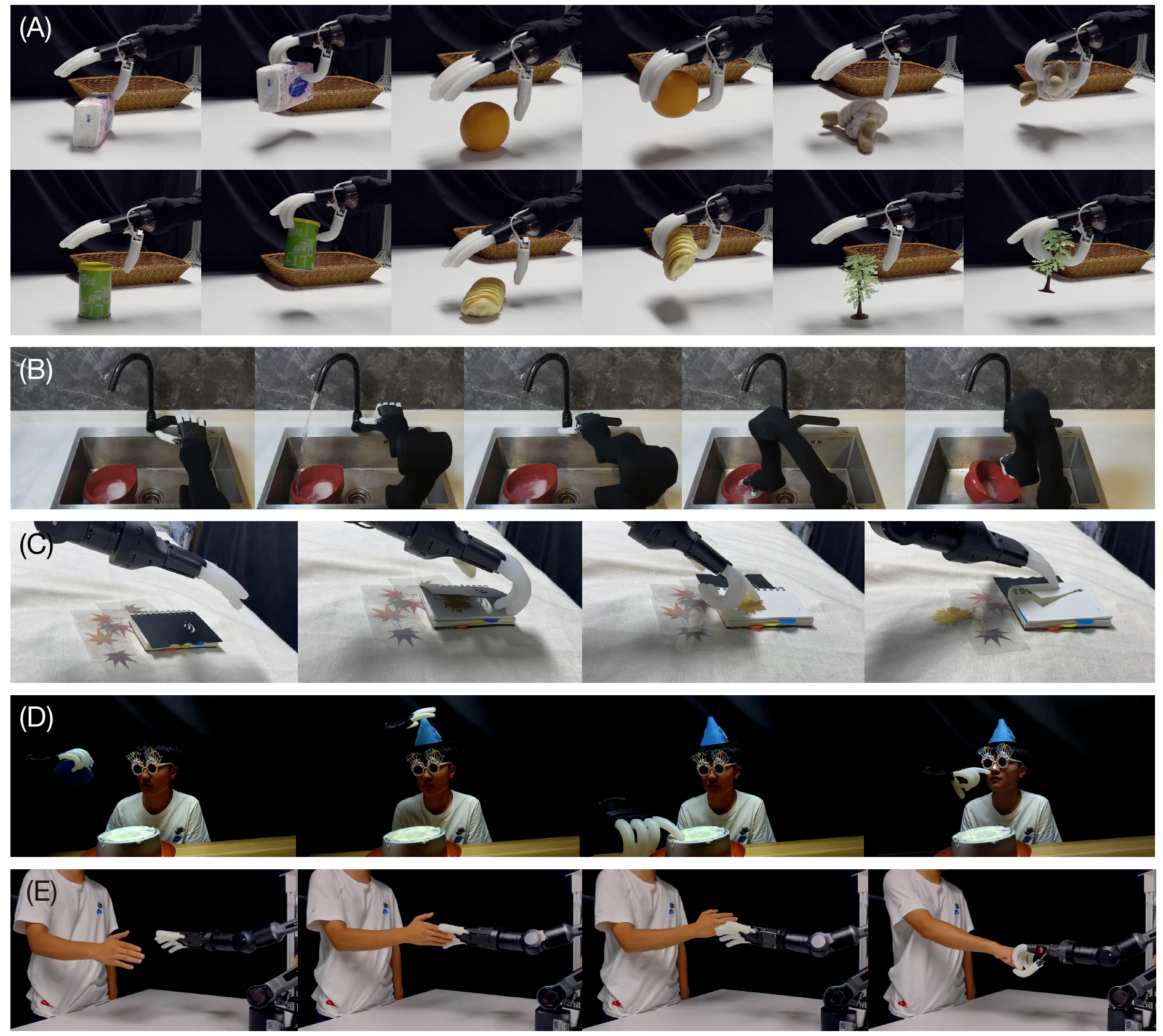} %
\caption{\textbf{Trajectory visualization.}
\textbf{(A)} Adaptive grasping: adaptive grasping of objects with diverse shapes and sizes.
\textbf{(B)} Ingredient rinsing: coordinated manipulation in a wet environment.
\textbf{(C)} Bookmark-aware page turning: gentle handling of delicate objects through compliant contact.
\textbf{(D)} Birthday celebration: party hat placement followed by a dab of cake frosting on the participant's nose.
\textbf{(E)} Human–robot handshake: a palm-to-palm tap, a back-of-hand tap, and a fist bump.
}

	\label{fig:trajectory} %
\end{figure}

\textbf{Structure of the dual-chamber soft finger.}
The index, middle, ring and little fingers each contained two independently pressurized pneumatic chambers that actuated the proximal and distal segments, respectively. Each dual-chamber soft finger has a layered structure (\textbf{Fig.~\ref{fig:softfinger}A}). The walls of the proximal and distal chambers are molded from Dragon Skin 20 and deform under pneumatic pressure. Endcaps seal the proximal and distal chambers, and separate air tubes allow each chamber to be pressurized independently. Helically wound polyethylene thread limits radial expansion during inflation. A 65Mn spring-steel sheet along the underside of the finger limits longitudinal extension on that side, causing the finger to bend towards the sheet. The sheet also supports the finger under load. The softer Ecoflex 00-30 outer skin deforms locally on contact to conform to the object's surface.

\textbf{Fabrication and assembly.}
The soft robotic hand was fabricated and assembled in four steps (\textbf{Fig.~\ref{fig:softfinger}B}). The chamber bodies and outer skins were fabricated in two successive molding steps, with the pneumatic connections, spring-steel sheets and fiber reinforcement integrated between them.

\noindent\textbf{1. Inner-chamber molding and demolding.}
To form the dual-chamber body, we mixed parts A and B of Dragon Skin 20 (Smooth-On) at a 1:1 mass ratio, degassed the mixture under vacuum and then poured it into a 3D-printed mold.
We aligned the cores with the mold cavities and clamped the mold shut. After curing the silicone at $25\,^\circ\mathrm{C}$ for 7~h, we removed the cores and demolded the chamber body.

\noindent\textbf{2. Air-tube and spring-steel sheet assembly.}
We inserted two air tubes, one into the proximal chamber and one into the distal chamber. We fitted the endcaps and sealed the joints with silicone adhesive (Sil-Poxy, Smooth-On). A 0.1-mm-thick 65Mn spring-steel sheet was aligned lengthwise along the underside of the chamber body and fastened to the finger base with screws.

\noindent\textbf{3. Fiber reinforcement and skin molding.}
We wound 0.8-mm-diameter polyethylene thread helically around the chamber body and placed the reinforced body in the outer mold. To form the finger skin, we mixed parts A and B of Ecoflex 00-30 (Smooth-On) at a 1:1 mass ratio and degassed the mixture under vacuum. We then injected it into the gap between the reinforced body and the mold wall, clamped the mold shut and cured the skin at $25\,^\circ\mathrm{C}$ for 6~h. We then demolded the finger and trimmed excess silicone.

\noindent\textbf{4. Full-hand integration.}
At the thumb carpometacarpal (CMC) joint, we mounted a single-chamber soft bending actuator on two servomotors arranged in series with orthogonal rotation axes. We inserted the finger bases into the corresponding slots in the palm frame and secured them with a removable palmar clamping plate screwed to the dorsal shell. Each chamber was connected to a separate pneumatic channel in the palm. This arrangement allowed individual fingers to be replaced independently.

\subsubsection*{Demonstration collection and dataset construction}
We designed a UMI-based handheld demonstration interface that decouples data collection from a specific robotic arm. Compared with arm teleoperation, direct handheld guidance reduces visual occlusion, delays in arm response and the need for repeated remote corrections, making demonstration collection more intuitive and efficient.
A 3D-printed bracket mounts the VR controller onto the five-fingered soft hand. The VR controller tracks the soft hand’s position and orientation, while button inputs select motion primitives and switch language instructions between task stages.
For the joint-by-joint baseline, a Manus glove records finger movements, which are mapped to independent actuator commands.
A 30-Hz logging loop records third-person and wrist RGB images, VR poses, primitive identifiers and task instructions.
After collection, VR poses are transformed into end-effector poses in the robot base frame.
For primitive-based control, each action comprises six arm joint angles and one primitive identifier. 

\subsubsection*{User study}
All experiments involving human participants were approved by the Institutional Review Board for Human Research Protections of Shanghai Jiao Tong University (E20250927C). All participants provided informed consent before participating in the study.

We recruited 10 volunteers (6 women and 4 men, aged 19–27 years) to evaluate the demonstration efficiency and user experience of joint-by-joint and primitive-based control. Each participant performed three trials of each of the three tasks (adaptive grasping, ingredient rinsing and bookmark-aware page turning) using each control interface. We recorded preparation time, calibration time, task execution time and the number of object slips during manipulation. Preparation involved putting on the Manus glove for joint-by-joint control and familiarizing oneself with the mapping between VR controller buttons and motion primitives for primitive-based control. Only joint-by-joint control required additional glove calibration. For each participant and task, we calculated the total demonstration time by adding the one-time preparation and calibration times to the mean execution time across three trials (\textbf{Fig.~\ref{fig:userstudy}C}). 
In \textbf{Fig.~\ref{fig:userstudy}C}, dots represent individual participants, diamonds indicate the mean, and error bars denote ±1 SD across the ten participants.
Object slips were summed across all participants for each task (\textbf{Fig.~\ref{fig:userstudy}D}).
After completing the trials, participants evaluated both interfaces using a five-point rating scale (1–5) across eight criteria: comfort, ease of use, intuitive control, ease of learning, setup simplicity, reduced precision demands, control accuracy and movement consistency. Higher scores indicated more favourable evaluations.

\subsubsection*{VLA fine-tuning and RL-token representation}

A demonstration-trained VLA policy provides strong visuomotor priors and reference trajectories for coordinating arm motion and hand primitives, yet imitation learning alone exhibits diminishing returns with additional demonstrations and remains vulnerable to execution-time deviations in approach, alignment, or deployment conditions that prevent effective contact. To address this limitation, our framework pairs the fine-tuned VLA with online RL policies that refine critical contact motions through real-world interaction. However, the VLA backbone outputs a high-dimensional sequence of multimodal tokens that is poorly suited as a direct state input for sample-efficient online RL. Compressing these internal features into a single compact vector, termed the RL token, retains task-relevant visual and semantic context while enabling lightweight downstream networks to adapt rapidly from limited real-world feedback. Moreover, because RL-token extraction reuses backbone features already computed during reference-action generation, it provides a shared observation representation for stage prediction and online action refinement without requiring an additional VLA forward pass. 

\paragraph{VLA fine-tuning.}
We first adapt a pretrained \(\pi_{0.5}\) model to each manipulation task using offline demonstrations. Conditioned on third-person and wrist-mounted RGB images and a task instruction, the model predicts action chunks comprising reference arm motions and motion primitive commands. Arm-joint targets are parameterized as relative offsets from the current joint configuration to facilitate smooth local trajectory generation, whereas primitive identifiers remain absolute commands for coordinated hand execution. Task adaptation follows the flow-matching training objective of \(\pi_{0.5}\), aligning the pretrained visuomotor prior with task-specific kinematics before online RL.
Third-person and wrist-mounted RGB images are resized to \(224\times224\) pixels and encoded into visual tokens, which are processed jointly with the tokenized task instruction by the \(\pi_{0.5}\) backbone. During execution, predicted joint offsets are added to the current joint positions to recover target joint angles. The flow-matching objective trains the model to predict the velocity field along interpolations between demonstration action chunks and Gaussian noise.

\paragraph{RL-token encoder architecture and training.}
We then freeze the fine-tuned VLA and train a dedicated representation encoder on the same demonstration dataset, following the query-readout and feature-reconstruction mechanism of RL Token (\textbf{Fig.~\ref{fig:policy}B}). Given the final-layer multimodal feature sequence \(\mathbf H\) from the VLA backbone, we append a learnable query token \(\mathbf e_{\mathrm{RL}}\) and process the augmented sequence with a Transformer encoder \(g_{\theta}\). The RL-token encoder \(g_{\theta}\) comprises eight Transformer layers with bidirectional self-attention. The output at the query position defines the compressed RL token \(\mathbf z_{\mathrm{RL}}\in\mathbb R^{2048}\):
\[
\mathbf z_{\mathrm{RL}}
=
g_{\theta}\!\left(
[\operatorname{sg}(\mathbf H);\,\mathbf e_{\mathrm{RL}}]
\right)_{\mathrm{last}},
\]
where \(\operatorname{sg}(\cdot)\) denotes the stop-gradient operator that keeps the VLA parameters fixed.

\paragraph{Feature reconstruction and training objective.}
To ensure that \(\mathbf z_{\mathrm{RL}}\) preserves fine-grained visual information, we train the RL-token encoder jointly with an auxiliary eight-layer Transformer decoder that autoregressively reconstructs the VLA's final-layer image features from the RL token and preceding image features. The target features incorporate information from the task instruction through the backbone's attention mechanism.
The decoder is trained with teacher forcing. To encourage reliance on the RL token, we independently set each preceding image feature token to zero with probability 0.2. The predicted image feature at position \(i\) is
\[
\widehat{\mathbf h}_{i}
=
D_{\phi}\!\left(
\mathbf z_{\mathrm{RL}},
\widetilde{\mathbf H}^{\mathrm{img}}_{<i}
\right),
\]
where \(D_{\phi}\) comprises the decoder and its output projection, and \(\widetilde{\mathbf H}^{\mathrm{img}}_{<i}\) denotes the preceding image features after gradient detachment and random zeroing. The reconstruction objective minimizes the mean squared error over valid image tokens,
\[
\mathcal L_{\mathrm{rec}}
=
\frac{
\sum_i m_i
\left\|
\widehat{\mathbf h}_{i}
-
\operatorname{sg}(\mathbf h_i^{\mathrm{img}})
\right\|_2^2
}{
d\sum_i m_i
}.
\]
Here, \(\mathbf h_i^{\mathrm{img}}\) denotes the target image feature at position \(i\), \(m_i\) indicates whether the corresponding token is valid, and \(d\) is the feature dimension. Training updates the RL-token encoder, query embedding, reconstruction decoder and output projection while keeping the VLA parameters fixed.

During deployment, this reconstruction decoder is discarded. Both the fine-tuned VLA and the RL-token encoder remain frozen throughout online adaptation, supplying reference actions and shared observation representations while restricting interaction-driven updates solely to the stage-specific policies and critics.

\subsubsection*{Temporal stage prediction and control switching}

In long-horizon manipulation, only specific contact-rich intervals require online RL refinement, whereas intervening approach and transfer motions can be executed reliably by the fine-tuned VLA policy. Restricting online adaptation to these critical stages focuses exploration on task bottlenecks while preserving efficient execution across the rest of the trajectory. Accordingly, we partition each task with \(K\) critical stages into \(2K+1\) phase classes comprising an initial interval, \(K\) critical stages, \(K-1\) intervening intervals, and a final interval.

We used GPT-6.1 Sol (OpenAI) to annotate the start and end times of each critical stage in demonstration videos based on predefined stage criteria. We manually spot-checked the annotations against the videos and corrected any discrepancies. The resulting temporal boundaries were converted into per-step phase labels.

Visually similar observations can recur at different points in a long-horizon task. Single-frame classification is often ambiguous. We therefore employ a temporal stage predictor that infers the current phase from both a causal history window \(\mathcal H_t\) of recent RL tokens and robot states and the current robot state \(\mathbf s_t\). The predictor outputs a categorical phase distribution:
\[
\mathbf p_t
=
\operatorname{softmax}
\left[
f_{\eta}(\mathcal H_t,\mathbf s_t)
\right],
\]
where \(\eta\) denotes the predictor parameters. Given per-step phase supervision labels \(y_{t,j}\) derived from task-stage boundaries, the predictor is trained offline using the cross-entropy loss:
\[
\mathcal L_{\mathrm{stage}}
=
-\mathbb E_t
\left[
\sum_{j=1}^{2K+1}
y_{t,j}\log p_{t,j}
\right].
\]
Both the VLA and the RL-token encoder remain frozen during predictor training, and the trained predictor is held fixed throughout subsequent online adaptation.

The history window \(\mathcal H_t\) is indexed by policy query times and contains only observations available up to the current query.
The temporal stage predictor \(f_{\eta}\) uses a shared linear projection to embed each historical RL-token and robot-state pair. The resulting embeddings are concatenated in temporal order and combined with a separate linear projection of the current robot state \(\mathbf s_t\). A multilayer perceptron then maps the combined representation to phase logits.

During closed-loop execution, the controller accepts a phase transition only after consecutive predictions agree and confirm adherence to the prescribed forward task sequence. Critical stages are invoked sequentially, and accepted task progress does not reverse in response to isolated classification fluctuations, preventing oscillatory switching. Within each critical stage, the controller activates the corresponding stage-specific RL policy, whereas VLA reference actions govern all intervening motions. Stage predictions also regulate execution speed: the soft hand's mechanical compliance accommodates local alignment errors during rapid approach and transfer, while reduced execution rates during critical stages allow finer contact adjustments.

\subsubsection*{Stage-specific online reinforcement learning}

Extending RL Token from single-phase refinement to multi-stage long-horizon manipulation introduces two key challenges: difficult credit assignment over long horizons under sparse rewards, and gradient interference across distinct manipulation stages. To resolve both issues without incurring additional VLA inference cost, we decouple policy optimization into stage-specific lightweight actor-critic modules built on top of the single shared, frozen VLA and RL-token encoder.

For each critical stage \(k\), we maintain an independent actor \(\pi_{\theta_k}\), twin critics \(Q_{\psi_{k,1}}, Q_{\psi_{k,2}}\) with corresponding target networks \(Q_{\bar\psi_{k,1}}, Q_{\bar\psi_{k,2}}\), and a dedicated replay buffer \(\mathcal B_k\) whose updates are restricted solely to data from stage \(k\). Conditioned on the observation \(x_t=(z_t,s_t)\), comprising the RL token and normalized robot state, together with the VLA reference action chunk \(A_t^{\mathrm{ref}}\) spanning \(C\) control steps, the actor predicts a refined action-chunk mean \(\mu_{\theta_k}(x_t, A_t^{\mathrm{ref}})\). Stage clips receive sparse terminal supervision: successful clips yield a reward of \(+1\) at the final sampled step, and all other steps receive zero reward. Treating each stage endpoint as terminal prevents value bootstrapping across stages and isolates credit assignment within each local contact interval.

Following RL Token, the twin critics take the minimum of their target estimates to mitigate value overestimation. The chunk-level temporal-difference target and objective are defined as
\begin{equation}
y_t=\sum_{j=0}^{C-1}\gamma^j r_{t+j}
+\gamma^C(1-d_t)\min_{i=1,2}Q_{\bar\psi_{k,i}}(x_{t+C},U'),
\end{equation}
\begin{equation}
\mathcal{L}_{Q,k}=\mathbb{E}_{\mathcal{B}_k}
\left[\sum_{i=1}^{2}\left(Q_{\psi_{k,i}}(x_t,A_t^{\mathrm{exec}})-y_t\right)^2\right],
\end{equation}
where \(d_t\) indicates stage termination, \(A_t^{\mathrm{exec}}\) is the executed action chunk, \(U'\) is sampled from \(\pi_{\theta_k}\) conditioned on the next observation and reference chunk, and gradients are stopped through \(y_t\).

The actor objective combines value maximization with intervention-aware supervision and temporal smoothness regularization:
\begin{equation}
\mathcal{L}_{\pi,k}=\mathbb{E}\left[
-\min_{i=1,2}Q_{\psi_{k,i}}(x_t,U_t)
+\beta\ell_{\mathrm{sup},t}
+\lambda_{\mathrm{s},k}\ell_{\mathrm{smooth},t}\right],
\end{equation}
where the expectation is taken over stage replay samples and actor samples \(U_t\sim\pi_{\theta_k}\). The supervision term anchors the actor to VLA reference actions on unassisted steps and to executed corrections when human intervention occurs:
\begin{equation}
\ell_{\mathrm{sup},t}=(1-I_t)\|\mu_t-A_t^{\mathrm{ref}}\|_2^2+w_{\mathrm{int}}I_t\|\mu_t-A_t^{\mathrm{exec}}\|_2^2,
\end{equation}
where \(I_t\) indicates chunks containing an operator correction, \(\mu_t\) is the predicted chunk mean for the training input, and \(w_{\mathrm{int}}\) weights corrective supervision. The temporal regularization term uses the full reference input and penalizes abrupt step-to-step changes in the learned residual correction:
\begin{equation}
\ell_{\mathrm{smooth},t}=\sum_{j=0}^{C-2}
\|\Delta_{t,j+1}-\Delta_{t,j}\|_2^2,
\end{equation}
with \(\Delta_{t,j}=[\mu_{\theta_k}(x_t,A_t^{\mathrm{ref}})-A_t^{\mathrm{ref}}]_j\).

\paragraph{Online RL architecture and optimization.}
Each stage-specific actor and critic is implemented as a multilayer perceptron with three hidden layers of 512 units and SiLU activations. During online data collection, fixed-scale exploration noise is added to the predicted action-chunk mean \(\mu_{\theta_k}\). Labelled interaction clips are stored in the corresponding stage-specific replay buffer \(\mathcal B_k\) at a stride of two control steps. Each entry records executed action chunks, reference action chunks and intervention indicators. Reference action chunks are recomputed using the frozen VLA and the committed action prefix.
Optimization proceeds asynchronously using AdamW with a learning rate of \(10^{-4}\), a discount factor of \(\gamma=0.995\) and a supervision weight of \(\beta=4\). Each admitted transition supports up to five critic updates. After warmup, the actor is updated every second critic update. Target networks are updated through Polyak averaging with a coefficient of \(0.001\). The temporal regularization coefficient is set to \(\lambda_{\mathrm{s},k}=0.1\) for ingredient rinsing and \(\lambda_{\mathrm{s},k}=0\) for configurations without temporal regularization.
For bookmark-aware page turning, training uses a minibatch size of 512 and a reference-input dropout rate of 50\%. Updated parameters are published every 50 learner steps. During execution, we apply action smoothing with a coefficient of \(0.8\) and a deviation bound of \(0.5\). The smoothing history is reset at episode and stage boundaries to prevent adjustments from carrying over between stages.

\subsubsection*{Experimental protocols and evaluation}
\paragraph{Overview of experimental protocols.}
We demonstrate SoftSkill across five real-world tasks (\textbf{Table~\ref{tab:supp-task-suite}}).
We quantitatively evaluate adaptive grasping, ingredient rinsing and bookmark-aware page turning over 30 trials per policy and condition. The birthday celebration and human–robot handshake are demonstrated under VLA control. Policy success rates across tasks are summarized in \textbf{Table~\ref{tab:supp-main-task-success}}. Environmental adaptation and perturbation results are summarized in \textbf{Table~\ref{tab:supp-pick-place-variants}}. Data collection and online RL adaptation costs are reported in \textbf{Table~\ref{tab:supp-demonstrations-and-corrections}}. Zero-shot evaluation settings are provided in \textbf{Table~\ref{tab:supp-zero-shot-generalization}}. \textbf{Table~\ref{tab:supp-control-success}} compares joint-by-joint and primitive-based control for multi-object grasping and bookmark-aware page turning. \textbf{Table~\ref{tab:supp-adaptive-success}} reports adaptive grasping success across demonstration counts and after online adaptation.

\paragraph{Adaptive grasping.}
The robot grasps objects of varying shapes, sizes and materials and places them in a designated basket.
Object positions are randomized within a \(40\,\mathrm{cm} \times 30\,\mathrm{cm}\) area on the tabletop.
The hand selects among two-finger, three-finger and five-finger grasps, while passive finger compliance allows it to conform to local contours during closure.

\textbf{\textit{Success}} requires depositing the object in the basket.
Object diversity poses \textit{\textbf{challenges}} for both visual perception and physical interaction. Transparent bread packaging and surface reflections can obscure object boundaries, complicating visual localization. During grasping and transport, the robot must maintain a secure grasp without damaging fragile objects. For example, excessive compression can deform block assemblies and origami pineapples, crush cookies or burst balloons.

We assess object generalization, environmental adaptation and robustness to human-induced perturbations under three conditions.

\textit{(i) Object generalization.}
We evaluate 15 objects seen during training and 15 unseen objects excluded from all demonstration collection and online RL training. \methodname{} achieves 100\% grasping success across both seen and unseen objects (\textbf{Table~\ref{tab:supp-main-task-success}}).

\textit{(ii) Environmental adaptation.}
We evaluate SoftSkill in six novel environments that differ in surface pattern, material or flatness. None of these environments are included in the SFT demonstrations.
In each environment, online RL starts from the same SFT checkpoint. 
We conduct 30 trials per environment before and after online adaptation, using both seen and unseen objects. Online RL increases the overall grasping success rate from 42.8\% (77/180) to 100\% (180/180) across the six environments (\textbf{Table~\ref{tab:supp-pick-place-variants}}).
Of the 180 post-adaptation trials, 90 involved held-out objects (15 per environment), covering 23 distinct objects across the six environments. SoftSkill succeeded in all 90 trials (\textbf{Table~\ref{tab:supp-zero-shot-generalization}}), demonstrating zero-shot generalization to objects excluded from both demonstration collection and online RL training.

\textit{(iii) Robustness to human-induced perturbations.}
To control for variations in object properties, we use the same orange across all trials. As the robotic hand reaches for the orange, an operator unexpectedly shifts it away from the intended grasp point. The robot must dynamically adjust its trajectory to grasp the displaced orange and transfer it to the basket. Online RL increases the grasping success rate under these perturbations from 0\% (0/30) to 93.3\% (28/30, \textbf{Table~\ref{tab:supp-pick-place-variants}}).

\paragraph{Ingredient rinsing.}
The robot turns on the tap to add water to the basin, shuts it off, gently stirs the rice underwater and pours off the rinse water, leaving the rice in the basin
(\textbf{Table~\ref{tab:supp-main-task-success}}).

\textbf{\textit{Adding water.}}
The robot uses four compliant fingers to open and close the hinged tap. As the handle pivots, the fingers adaptively deform to maintain contact, allowing the hand to exert torque about the hinge without precisely following the handle’s arc. Success requires the robot to initiate and fully stop the flow of water into the basin.

\textbf{\textit{Stirring the rice.}}
After turning off the tap, the robot lowers its soft hand into the water and rhythmically flexes and extends four fingers. These coordinated finger movements generate water currents that agitate and redistribute the rice grains throughout the basin.

\textbf{\textit{Draining.}}
The robot presses down on one side of the basin, tilting it to pour off the rinse water while keeping the rice inside. It then returns the basin to its original level position.

Overall \textbf{\textit{success}} requires the robot to complete the entire rinsing sequence - turning on the tap to add water, turning it off, stirring the rice and draining the rinse water.

To evaluate zero-shot generalization, we deploy the policy trained exclusively on rice to rinse mushrooms, cherry tomatoes, blueberries and beans without further adaptation. These ingredients differ markedly from rice in visual appearance, including colour and surface texture, as well as in size and shape.

\paragraph{Bookmark-aware page turning.}
The robot gently lifts the book cover, delicately sweeps the leaf-shaped bookmark aside with its index finger and carefully turns a single page without disturbing the pages beneath it (\textbf{Table~\ref{tab:supp-main-task-success}}).

\textbf{\textit{Cover opening.}}
The robot curls its fingers slightly to hook its fingertips under the edge of the black cover, then opens the book flat to reveal the bookmark. The robot must precisely position its fingertips beneath the narrow edge of the cover and maintain contact as it pivots open.

\textbf{\textit{Bookmark removal.}}
With the other fingers curled towards the palm, the robot gently places the tip of its extended index finger on the bookmark. As the hand draws back, the index finger curls slightly, sliding the delicate bookmark off the page without damaging it.

\textbf{\textit{Single-page turning.}}
After removing the bookmark, the robot opens its hand and gently sweeps its fingertips across the top page. The soft fingertips adaptively conform to the paper as it bends, allowing the robot to separate and turn a single page while leaving the underlying pages undisturbed.

Overall \textbf{\textit{success}} requires the robot to hook its fingertips beneath the narrow edge of the cover and open the book flat, remove the fragile bookmark without creasing or tearing it, and turn exactly one page without disturbing the underlying sheets, all within a single trial.

To evaluate zero-shot generalization, we test \methodname{} on 29 previously unseen leaf-shaped bookmarks. The bookmarks vary in colour and stem length, with shapes ranging from rounded fans to deeply lobed maple leaves. Because the thin bookmarks lie flat against the paper, the robot must gently slide each bookmark off with its index finger without damaging it or disturbing the underlying page. Without further training or adaptation, \methodname{} successfully completes the full three-stage sequence with each of the 29 bookmarks (\textbf{Table~\ref{tab:supp-zero-shot-generalization}}).

\paragraph{Human--robot interaction.}
We demonstrate two tasks involving close physical interaction with humans: Birthday celebration and Human–robot handshake. During the birthday celebration, the robot places a party hat on the participant’s head and gently dabs cream onto the tip of their nose. During the handshake, the robot and the participant first touch palms, then tap the backs of their hands together and finish with a fist bump.

\textbf{\textit{Birthday celebration.}}
The sequence requires the robot to accurately position the hat on the participant’s head and then gently dab cream onto the tip of their nose with its index finger.

\textit{(i) Hat placement.}
The robot grasps the party hat, carefully aligns it above the participant’s head and gently lowers it into place. It then opens its fingers and withdraws the hand without disturbing the hat or making unintended contact with the participant’s head.

\textit{(ii) Cream pickup.}
The robot gently picks up a small dab of cream from the cake with the tip of its index finger and brings it towards the participant’s nose.

\textit{(iii) Cream transfer.}
With a light touch of its soft fingertip, the robot leaves a small dab of cream on the tip of the participant’s nose.

\textbf{\textit{Human--robot handshake.}}
The robot must coordinate its movements with the participant, rotating its hand to transition from palm-to-palm to back-of-hand contact before curling its fingers into a fist for the final bump. Each transition requires coordination of hand orientation and timing.

\textit{(i) Open-hand contact.}
The robot and the participant tap hands twice, first with their palms and then with the backs of their hands.

\textit{(ii) Fist bump.}
They then curl fingers into fists and gently bump knuckles to complete greeting.

\clearpage

\clearpage
\begingroup
\makeatletter
\@ifpackageloaded{caption}{%
  \captionsetup[table]{justification=raggedright,singlelinecheck=false}%
}{%
  \long\def\@makecaption#1#2{%
    \vskip\abovecaptionskip
    {\raggedright\textbf{#1:}\enspace #2\par}%
    \vskip\belowcaptionskip
  }%
}
\makeatother

\begingroup

\setlength{\tabcolsep}{3pt}
\renewcommand{\arraystretch}{1}

\newlength{\SsevenWidth}
\newlength{\SsevenPhaseWidth}
\newlength{\SsevenFrameWidth}
\newlength{\SsevenFrameHeight}
\newlength{\SsevenCommandWidth}
\newlength{\SsevenHoldWidth}
\setlength{\SsevenWidth}{\linewidth}
\setlength{\SsevenPhaseWidth}{0.175\SsevenWidth}
\setlength{\SsevenFrameWidth}{0.22\SsevenWidth}
\setlength{\SsevenFrameHeight}{0.061\textheight}
\newcommand{\SsevenDurationLabel}{\textbf{Duration~(s)}}
\settowidth{\SsevenHoldWidth}{\small\SsevenDurationLabel}
\addtolength{\SsevenHoldWidth}{2pt}
\setlength{\SsevenCommandWidth}{%
  \dimexpr\SsevenWidth-\SsevenPhaseWidth-\SsevenFrameWidth
    -\SsevenHoldWidth-6\tabcolsep\relax}

\newcommand{\SsevenCenter}[1]{%
  \raisebox{\dimexpr(\depth-\height)/2\relax}{#1}}
\newcommand{\SsevenRoman}{\normalfont\rmfamily\mdseries\upshape}
\newcommand{\SsevenBodyFont}{\footnotesize}
\newcommand{\SsevenLines}[1]{%
  \renewcommand{\baselinestretch}{1}%
  \SsevenRoman\SsevenBodyFont
  \renewcommand{\arraystretch}{0.96}%
  \begin{tabular}[c]{@{}c@{}}
    #1
  \end{tabular}}

\newlength{\SsevenBitWidth}
\newlength{\SsevenMotorWidth}
\setlength{\SsevenBitWidth}{10pt}
\setlength{\SsevenMotorWidth}{17pt}

\ExplSyntaxOn
\seq_new:N \l_sseven_fields_seq
\NewDocumentCommand{\SsevenFieldCells}{mm}
  {
    \seq_set_split:Nnn \l_sseven_fields_seq {;} {#1}
    \seq_map_indexed_inline:Nn \l_sseven_fields_seq
      {
        \int_compare:nNnTF {##1} < {19}
          { \makebox[\SsevenBitWidth][c]{##2} }
          { \makebox[\SsevenMotorWidth][c]{##2} }
        \int_compare:nNnT {##1} < {20} { \makebox[0pt][c]{#2} }
      }
  }
\ExplSyntaxOff

\newsavebox{\SsevenCommandBox}
\newcommand{\SsevenFitCommand}[1]{%
  \sbox{\SsevenCommandBox}{#1}%
  \SsevenCenter{%
    \ifdim\wd\SsevenCommandBox>\SsevenCommandWidth
      \resizebox{\SsevenCommandWidth}{\height}{\usebox{\SsevenCommandBox}}%
    \else
      \usebox{\SsevenCommandBox}%
    \fi}}
\newcommand{\SsevenCommands}[1]{\SsevenFitCommand{\SsevenLines{#1}}}
\newcommand{\SsevenFieldHeader}{%
  \SsevenFitCommand{%
    \SsevenRoman\fontsize{7.5}{9.5}\selectfont
    \SsevenFieldCells{V1;V2;V3;P1;P2;P3;V4;V5;V6;P4;P5;P6;V7;V8;V9;P7;P8;P9;M1;M2}{}}}

\newcommand{\SsevenRow}[4]{%
  \noalign{\vskip 3.5pt}%
  \SsevenCenter{\includegraphics[page=#2,width=0.94\SsevenFrameWidth,%
    height=\SsevenFrameHeight,keepaspectratio]{imgs/table-s7-frames.pdf}} &
  \SsevenCenter{\parbox{\SsevenPhaseWidth}{\raggedright\SsevenBodyFont #1}} &
  \SsevenCommands{#3} &
  \SsevenCenter{\SsevenLines{#4}}\tabularnewline}
\newcommand{\SsevenHeading}[3][\centering]{%
  \SsevenCenter{\parbox{#2}{#1\textbf{#3}}}}
\newcommand{\SsevenHeader}{%
  \noalign{\hrule height 0.85pt}%
  \SsevenHeading{\SsevenFrameWidth}{Representative frame} &
  \SsevenHeading[\raggedright]{\SsevenPhaseWidth}{Phase} &
  \SsevenHeading{\SsevenCommandWidth}{Controller command} &
  \SsevenCenter{\makebox[\SsevenHoldWidth][c]{\SsevenDurationLabel}}\tabularnewline
  & & \SsevenFieldHeader & \tabularnewline
  \noalign{\vskip 6pt}%
  \hline}

\newcommand{\SsevenGroupRule}{%
  \noalign{\nobreak\vskip 3pt\hrule height 0.4pt\penalty 0}}
\newcommand{\SsevenTask}[2]{%
  \noalign{\vskip #1}%
  \multicolumn{4}{@{}l@{}}{\textbf{#2}}\tabularnewline*[3pt]}
\newcommand{\SsevenDemo}[1]{%
  \multicolumn{4}{@{}l@{}}{\textit{#1}}\tabularnewline*[2pt]}

\noindent\begin{minipage}{\linewidth}
  \captionsetup{type=table}
  \renewcommand{\baselinestretch}{1.12}\small\selectfont
  \centering
  \setlength{\abovecaptionskip}{0pt}
  \setlength{\belowcaptionskip}{4pt}
  \caption{\textbf{A shared pump--valve mapping supports reusable multifinger coordination.}
    V and P denote solenoid valves and air pumps, respectively.
    The thumb uses a single pump--valve pair, whereas each of the other four
    fingers uses two pairs to independently actuate the proximal and distal
    segments.}
  \label{tab:supp-valve-pairs}
  {\small\raggedright
    \renewcommand{\arraystretch}{1.20}%
    \noindent\begin{tabular*}{\SsevenWidth}
      {@{\hspace{12pt}\extracolsep{\fill}}lccccc@{\hspace{12pt}}}
      \hline
      \noalign{\vskip 2pt}
      \textbf{Finger segment} & \textbf{Thumb} & \textbf{Index} &
        \textbf{Middle} & \textbf{Ring} & \textbf{Little}\\
      \noalign{\vskip 2pt}
      \hline
      \noalign{\vskip 2pt}
      Distal & V1/P1 & V2/P2 & V4/P4 & V6/P6 & V8/P8\\
      Proximal & \textemdash & V3/P3 & V5/P5 & V7/P7 & V9/P9\\
      \hline
    \end{tabular*}\par}
\end{minipage}\par

\renewcommand{\baselinestretch}{1.12}\small\selectfont
\setlength{\LTleft}{0pt}
\setlength{\LTright}{0pt}
\setlength{\LTpre}{12pt}%
\setlength{\LTpost}{6pt}

\makeatletter
\long\def\LT@makecaption#1#2#3{%
  \multicolumn{4}{@{}p{\SsevenWidth}@{}}{%
    \begingroup
      \def\@captype{table}%
      \@ifpackageloaded{caption}{%
        \caption@setoptions{table}%
        \caption@setautoposition{t}%
      }{}%
      \setlength{\abovecaptionskip}{0pt}%
      \setlength{\belowcaptionskip}{4pt}%
      \normalsize
      \@makecaption{#1{#2}}{\ignorespaces#3}\par
    \endgroup}}
\makeatother

\begin{longtable}{@{}clcc@{}}
  \caption[Actuation sequences for reusable motion primitives.]{%
    \textbf{Actuation sequences for reusable motion primitives.}
    Each motion primitive consists of a predefined sequence of coordinated
    pneumatic and thumb-motor commands. V1--V9 and P1--P9 indicate the states
    of the solenoid valves and air pumps, respectively, while M1 and M2
    specify the two thumb-base motor positions.}%
    \label{tab:supp-pneumatic-commands}\tabularnewline
  \SsevenHeader
  \SsevenTask{4pt}{Adaptive grasping}
  \endfirsthead

  \SsevenHeader
  \endhead

  \noalign{\vskip 4pt\hrule height 0.85pt}
  \endfoot

  \noalign{\vskip 4pt\hrule height 0.85pt}
  \endlastfoot

    \SsevenRow{Enveloping grasp}{1}
      {\SsevenFieldCells{0;0;0;0;0;0;0;0;0;0;0;0;0;0;0;0;0;0;132;48}{;}\\
       \SsevenFieldCells{0;0;0;0;0;1;0;0;0;0;1;0;0;0;0;1;0;1;132;48}{;}\\
       \SsevenFieldCells{0;0;0;1;1;1;0;0;0;1;1;1;0;0;0;1;1;1;132;48}{;}\\
       \SsevenFieldCells{0;0;0;1;0;0;0;0;0;0;0;0;0;0;0;0;0;0;132;48}{;}\\
       \SsevenFieldCells{0;0;0;0;0;0;0;0;0;0;0;0;0;0;0;0;0;0;132;48}{;}}
      {0.5\\ 0.5\\ 1.2\\ 1.2\\ 0.02}

    \SsevenRow{Three-finger pinch}{2}
      {\SsevenFieldCells{0;0;0;0;0;0;0;0;0;0;0;0;0;0;0;0;0;0;132;48}{;}\\
       \SsevenFieldCells{0;0;0;1;1;1;0;0;0;1;1;0;0;0;0;0;0;0;132;48}{;}\\
       \SsevenFieldCells{0;0;0;0;0;0;0;0;0;0;0;0;0;0;0;0;0;0;132;48}{;}}
      {0.5\\ 1.4\\ 0.02}

    \SsevenRow{Two-finger pinch}{3}
      {\SsevenFieldCells{0;0;0;0;0;0;0;0;0;0;0;0;0;0;0;0;0;0;132;55}{;}\\
       \SsevenFieldCells{0;0;0;1;1;1;0;0;0;0;0;0;0;0;0;0;0;0;132;55}{;}\\
       \SsevenFieldCells{0;0;0;0;0;0;0;0;0;0;0;0;0;0;0;0;0;0;132;55}{;}}
      {0.5\\ 1.2\\ 0.02}

    \SsevenGroupRule
    \SsevenTask{4pt}{Ingredient rinsing}

    \SsevenRow{Faucet manipulation}{4}
      {\SsevenFieldCells{0;0;0;0;1;0;0;0;0;1;0;1;0;0;0;0;1;0;75;130}{;}\\
       \SsevenFieldCells{0;0;0;0;0;0;0;0;0;1;1;1;0;0;0;1;0;1;75;130}{;}\\
       \SsevenFieldCells{0;0;0;0;0;0;0;0;0;0;0;0;0;0;0;0;0;0;75;130}{;}}
      {0.9\\ 0.5\\ 0.02}

    \SsevenRow{Pre-dip flexion}{5}
      {\SsevenFieldCells{0;0;0;0;0;0;0;0;0;0;0;0;0;0;0;0;0;0;120;106}{;}\\
       \SsevenFieldCells{0;0;0;0;0;1;0;0;0;0;1;0;0;0;0;1;0;1;120;106}{;}\\
       \SsevenFieldCells{0;0;0;0;1;1;0;0;0;1;1;1;0;0;0;1;1;1;120;106}{;}\\
       \SsevenFieldCells{0;0;0;0;0;0;0;0;0;0;0;0;0;0;0;0;0;0;120;106}{;}}
      {0.5\\ 1.0\\ 0.5\\ 0.02}

    \SsevenRow{Stirring the rice}{6}
      {\SsevenFieldCells{1;1;1;0;0;0;1;1;1;0;0;0;1;1;1;0;0;0;135;126}{;}\\
       \SsevenFieldCells{0;0;0;0;1;1;0;0;0;1;1;1;0;0;0;1;1;1;135;126}{;}\\
       \SsevenFieldCells{1;1;1;0;0;0;1;1;1;0;0;0;1;1;1;0;0;0;135;126}{;}\\
       \SsevenFieldCells{0;0;0;0;1;1;0;0;0;1;1;1;0;0;0;1;1;1;135;126}{;}\\
       \SsevenFieldCells{1;1;1;0;0;0;1;1;1;0;0;0;1;1;1;0;0;0;135;126}{;}\\
       \SsevenFieldCells{0;0;0;0;1;1;0;0;0;1;1;1;0;0;0;1;1;1;135;126}{;}\\
       \SsevenFieldCells{0;0;0;0;0;0;0;0;0;0;0;0;0;0;0;0;0;0;135;126}{;}}
      {0.8\\ 0.5\\ 0.8\\ 0.5\\ 0.8\\ 0.5\\ 0.02}

    \SsevenRow{Draining}{7}
      {\SsevenFieldCells{1;1;1;0;0;0;1;1;1;0;0;0;1;1;1;0;0;0;75;130}{;}}
      {0.8}

    \SsevenTask{4pt}{Bookmark-aware page turning}

    \SsevenRow{Cover opening}{8}
      {\SsevenFieldCells{0;0;0;0;1;0;0;0;0;1;0;1;0;0;0;0;1;0;100;60}{;}\\
       \SsevenFieldCells{0;0;0;0;0;0;0;0;0;0;0;0;0;0;0;0;0;0;100;60}{;}}
      {1.0\\ 0.02}

    \SsevenRow{Bookmark removal}{9}
      {\SsevenFieldCells{0;0;0;0;0;0;0;0;0;1;1;1;0;0;0;1;1;1;100;60}{;}\\
       \SsevenFieldCells{0;0;0;0;0;0;0;0;0;0;0;0;0;0;0;0;0;0;100;60}{;}\\
       \SsevenFieldCells{0;0;0;0;1;0;0;0;0;0;0;0;0;0;0;0;0;0;100;60}{;}\\
       \SsevenFieldCells{0;0;0;0;0;0;0;0;0;0;0;0;0;0;0;0;0;0;100;60}{;}}
      {1.5\\ 4.0\\ 0.5\\ 0.02}

    \SsevenRow{Page turning}{10}
      {\SsevenFieldCells{1;1;1;0;0;0;1;1;1;0;0;0;1;1;1;0;0;0;100;60}{;}}
      {0.02}

    \SsevenTask{4pt}{Human--robot interaction}
    \SsevenDemo{Birthday celebration}

    \SsevenRow{Hat pickup}{13}
      {\SsevenFieldCells{0;0;0;0;0;0;0;0;0;0;0;0;0;0;0;0;0;0;40;30}{;}\\
       \SsevenFieldCells{0;0;0;0;0;1;0;0;0;0;1;0;0;0;0;1;0;1;40;30}{;}\\
       \SsevenFieldCells{0;0;0;0;1;1;0;0;0;1;1;1;0;0;0;1;1;1;40;30}{;}\\
       \SsevenFieldCells{0;0;0;1;0;0;0;0;0;0;0;0;0;0;0;0;0;0;40;30}{;}\\
       \SsevenFieldCells{0;0;0;0;0;0;0;0;0;0;0;0;0;0;0;0;0;0;40;30}{;}}
      {0.5\\ 1.0\\ 0.5\\ 1.0\\ 0.02}

    \noalign{\nobreak}
    \SsevenRow{Hat placement}{14}
      {\SsevenFieldCells{1;1;1;0;0;0;1;1;1;0;0;0;1;1;1;0;0;0;100;30}{;}}
      {0.3}

    \noalign{\nobreak}
    \SsevenRow{Cream pickup}{15}
      {\SsevenFieldCells{0;0;0;0;0;0;0;0;0;1;1;1;0;0;0;1;1;1;40;30}{;}\\
       \SsevenFieldCells{0;0;0;0;0;0;0;0;0;0;0;0;0;0;0;0;0;0;40;30}{;}}
      {0.5\\ 0.02}

    \noalign{\vskip 3pt}
    \SsevenDemo{Human--robot handshake}

    \SsevenRow{Hand taps}{11}
      {\SsevenFieldCells{1;1;1;0;0;0;1;1;1;0;0;0;1;1;1;0;0;0;75;130}{;}}
      {0.8}

    \noalign{\nobreak}
    \SsevenRow{Fist bump}{12}
      {\SsevenFieldCells{0;0;0;0;0;0;0;0;0;0;0;0;0;0;0;0;0;0;120;106}{;}\\
       \SsevenFieldCells{0;0;0;0;0;1;0;0;0;0;1;0;0;0;0;1;0;1;120;106}{;}\\
       \SsevenFieldCells{0;0;0;0;1;1;0;0;0;1;1;1;0;0;0;1;1;1;120;106}{;}\\
       \SsevenFieldCells{0;0;0;0;0;0;0;0;0;0;0;0;0;0;0;0;0;0;120;106}{;}}
      {0.5\\ 1.0\\ 0.5\\ 0.02}

\end{longtable}
\endgroup
\clearpage

\begin{table}
  \renewcommand{\baselinestretch}{1.12}\small\selectfont
  \setlength{\abovecaptionskip}{0pt}
  \setlength{\belowcaptionskip}{4pt}
  \centering
  \caption{\textbf{Overview of real-world tasks and their key challenges.}
  The tasks encompass interactions with objects of varying physical properties, flowing water, delicate materials and humans, placing distinct demands on grasp stability, contact precision and motion coordination.}
  \label{tab:supp-task-suite}
  \setlength{\tabcolsep}{3pt}
  \renewcommand{\arraystretch}{1.20}
  \begin{tabular}{@{}p{0.175\linewidth}p{0.26\linewidth}
                     p{\dimexpr0.565\linewidth-4\tabcolsep\relax}@{}}
    \noalign{\hrule height 0.85pt}
    \raggedright\textbf{Task}
      & \raggedright\textbf{Interaction conditions}
      & \raggedright\textbf{Key challenges}
      \tabularnewline
    \hline
    \raggedright Adaptive grasping
      & \raggedright Objects with diverse visual and physical properties
      & \raggedright Grasping diverse objects, environmental adaptation, perturbation robustness and zero-shot generalization
      \tabularnewline[4pt]
    \raggedright Ingredient rinsing
      & \raggedright Long-horizon manipulation involving hinged tap and flowing water
      & \raggedright Reliable operation of a hinged tap, underwater stirring, controlled draining without ingredient loss and zero-shot generalization to unseen ingredients
      \tabularnewline[4pt]
    \raggedright Bookmark-aware page turning
      & \raggedright Long-horizon manipulation of bookmarks and pages
      & \raggedright Precise fingertip placement beneath the cover edge, gentle removal of fragile bookmarks, single-page turning and zero-shot generalization to unseen bookmarks
      \tabularnewline[4pt]
    \raggedright Human--robot interaction
      & \raggedright Handling viscous cream and close physical interaction with humans
      & \raggedright Precise hat placement, gentle transfer of cream to the participant’s nose and coordinated hand movements during the human–robot handshake
      \tabularnewline
    \noalign{\hrule height 0.85pt}
  \end{tabular}
\end{table}

\begin{table}
  \renewcommand{\baselinestretch}{1.12}\small\selectfont
  \setlength{\abovecaptionskip}{0pt}
  \setlength{\belowcaptionskip}{4pt}
  \centering
  \caption{\textbf{Policy success rates (\%) across tasks.}
  \methodname{} enables reliable real-world manipulation across all three tasks (\textbf{Fig.~\ref{fig:experiment}A}).}
  \label{tab:supp-main-task-success}
  \renewcommand{\arraystretch}{1.20}

  \begin{tabular}{@{}p{0.52\linewidth}
    p{\dimexpr0.24\linewidth-2\tabcolsep\relax}
    p{\dimexpr0.24\linewidth-2\tabcolsep\relax}@{}}
    \noalign{\hrule height 0.85pt}
    \textbf{Task}
      & \centering\textbf{$\pi_{0.5}$ (SFT)}
      & \centering\textbf{\methodname{} (Ours)}
      \tabularnewline
    \hline
    Adaptive grasping
      & \centering 25/30 (83.3\%)
      & \centering 30/30 (100\%)
      \tabularnewline
    Ingredient rinsing
      & \centering 16/30 (53.3\%)
      & \centering 28/30 (93.3\%)
      \tabularnewline
    Bookmark-aware page turning
      & \centering 24/30 (80.0\%)
      & \centering 30/30 (100\%)
      \tabularnewline
    \noalign{\hrule height 0.85pt}
  \end{tabular}
\end{table}

\begin{table}
  \renewcommand{\baselinestretch}{1.12}\small\selectfont
  \setlength{\abovecaptionskip}{0pt}
  \setlength{\belowcaptionskip}{4pt}
  \centering
  \caption{\textbf{Policy success rates (\%) in 6 new environments
  and under human-applied disturbances.}
  Online adaptation enables reliable grasping despite environmental
  changes and external disturbances (\textbf{Fig.~\ref{fig:experiment}, C and D}).}
  \label{tab:supp-pick-place-variants}
  \setlength{\tabcolsep}{3pt}
  \renewcommand{\arraystretch}{1.20}

  \begin{tabular*}{\linewidth}{@{\extracolsep{\fill}}lcccc@{}}
    \noalign{\hrule height 0.85pt}
    \textbf{Condition}
      & \textbf{$\pi_{0.5}$ (SFT)}
      & \multicolumn{3}{@{}c@{}}{\textbf{\methodname~(Ours)}}
      \tabularnewline
    \cline{3-5}
      & & \textbf{Seen objects}
      & \textbf{Held-out objects}
      & \textbf{Overall} \tabularnewline
    \hline
    Black grid
      & 13/30 (43\%) & 15/15 & 15/15 & 30/30 (100\%) \tabularnewline
    Pink grid
      & 12/30 (40\%) & 15/15 & 15/15 & 30/30 (100\%) \tabularnewline
    Grey
      & 18/30 (60\%) & 15/15 & 15/15 & 30/30 (100\%) \tabularnewline
    Dotted
      & 12/30 (40\%) & 15/15 & 15/15 & 30/30 (100\%) \tabularnewline
    Yellow grid
      & 12/30 (40\%) & 15/15 & 15/15 & 30/30 (100\%) \tabularnewline
    Uneven surface
      & 10/30 (33\%) & 15/15 & 15/15 & 30/30 (100\%) \tabularnewline
    Object perturbation
      & 0/30 (0\%) & --- & --- & 28/30 (93.3\%) \tabularnewline
    \noalign{\hrule height 0.85pt}
  \end{tabular*}
\end{table}

\begin{table}
  \renewcommand{\baselinestretch}{1.12}\small\selectfont
  \setlength{\abovecaptionskip}{0pt}
  \setlength{\belowcaptionskip}{4pt}
  \centering
  \caption{\textbf{Time costs of demonstration collection and online RL adaptation.}
    We compare demonstration collection time, active human intervention time
    and total adaptation time across tasks and conditions, together with the corresponding demonstration and online interaction clip counts.
    All six environmental adaptation experiments start from the same VLA checkpoint trained on the original 100 demonstrations.
    }
  \label{tab:supp-demonstrations-and-corrections}

  \setlength{\tabcolsep}{1.5pt}
  \renewcommand{\arraystretch}{1.15}
  \newcommand{\twoLineHead}[2]{%
    \begin{tabular}{@{}c@{}}\textbf{#1}\\\textbf{#2}\end{tabular}}

  \begin{tabular*}{\linewidth}{@{\extracolsep{\fill}}lccccc@{}}
    \toprule[0.85pt]
    \textbf{Task / condition}
      & \multicolumn{2}{c}{\textbf{UMI demonstrations}}
      & \multicolumn{3}{c@{}}{\textbf{Online RL}} \\
    \cmidrule(l{2pt}r{5pt}){2-3}\cmidrule(l{5pt}){4-6}
      & \textbf{Count}
      & \twoLineHead{Collection}{time}
      & \twoLineHead{Online}{interaction}
      & \twoLineHead{Active}{keyboard time}
      & \twoLineHead{Adaptation}{time} \\
    \midrule
    \multicolumn{6}{@{}l}{Adaptive grasping} \\
    \quad In-distribution environment & 100 & 15.03 min & 23 & 1.81 min & 2.72 min \\
    \quad Black grid                  & 100 & 15.03 min & 18 & 1.26 min & 2.16 min \\
    \quad Pink grid                   & 100 & 15.03 min & 19 & 1.23 min & 2.29 min \\
    \quad Grey                        & 100 & 15.03 min & 15 & 1.16 min & 1.77 min \\
    \quad Dotted                      & 100 & 15.03 min & 17 & 1.35 min & 1.94 min \\
    \quad Yellow grid                 & 100 & 15.03 min & 15 & 1.15 min & 1.69 min \\
    \quad Uneven surface              & 100 & 15.03 min & 20 & 1.38 min & 2.29 min \\
    \addlinespace[3pt]
    Ingredient rinsing               & 150 & 72 min    & 23 & 1.54 min & 10.27 min \\
    \raggedright Bookmark-aware page turning
                                     & 93 & 26.1 min  & 55 & 2.4 min  & 12.52 min \\
    \bottomrule[0.85pt]
  \end{tabular*}
\end{table}

\begin{table}
  \renewcommand{\baselinestretch}{1.12}\small\selectfont
  \centering
  \setlength{\abovecaptionskip}{0pt}
  \setlength{\belowcaptionskip}{4pt}
  \caption{\textbf{Zero-shot generalization of SoftSkill.}
    We evaluate SoftSkill on 15 unseen objects in the training environment and conduct 90 additional trials across six new environments. SoftSkill
    also generalizes to 29 unseen bookmarks in page turning and four unseen ingredient categories in rinsing (\textbf{Fig.~\ref{fig:experiment}E}).
    }
  \label{tab:supp-zero-shot-generalization}
  \label{tab:supp-bookmark-generalization}
  \setlength{\tabcolsep}{3pt}
  \renewcommand{\arraystretch}{1.20}

  \begin{tabular}{@{}p{0.295\linewidth}
    p{0.33\linewidth}
    p{0.195\linewidth}
    p{\dimexpr0.18\linewidth-6\tabcolsep\relax}@{}}
    \noalign{\hrule height 0.85pt}
    \raggedright\textbf{Task}
      & \centering\textbf{Training conditions}
      & \centering\textbf{Held-out test cases}
      & \centering\textbf{Results} \tabularnewline
    \hline
    \raggedright Adaptive grasping
      & \centering In-distribution environment
      & \centering 15 objects
      & \centering 15/15 (100\%) \tabularnewline[3pt]
    \raggedright Adaptive grasping
      & \centering 6 out-of-distribution environments
      & \centering 23 objects
      & \centering 90/90 (100\%) \tabularnewline[3pt]
    \raggedright Bookmark-aware page turning
      & \centering A single bookmark
      & \centering 29 leaf bookmarks
      & \centering 29/29 (100\%) \tabularnewline[3pt]
    \raggedright Ingredient rinsing
      & \centering Rice only
      & \centering 4 ingredients
      & \centering 4/4 (100\%) \tabularnewline[3pt]
    \noalign{\hrule height 0.85pt}
  \end{tabular}
\end{table}

\clearpage

\begin{table}
  \renewcommand{\baselinestretch}{1.12}\small\selectfont
  \centering
  \setlength{\abovecaptionskip}{0pt}
  \setlength{\belowcaptionskip}{4pt}
  \caption{\textbf{Task success rates under joint-by-joint and primitive-based control.}
    Entries show successful trials out of 30 and the corresponding success rate for each control method and demonstration count (\textbf{Fig.~\ref{fig:userstudy}F}).}
  \label{tab:supp-control-success}
  \setlength{\tabcolsep}{3pt}
  \renewcommand{\arraystretch}{1.20}
  \begin{tabular*}{\linewidth}{@{\extracolsep{\fill}}lccc@{}}
    \noalign{\hrule height 0.85pt}
    \textbf{Task} & \textbf{Demonstrations} & \textbf{Joint-by-joint control} & \textbf{Primitive-based control} \tabularnewline
    \hline
    Multi-object grasping & 100 & 0/30 (0.0\%) & 13/30 (43.3\%) \tabularnewline[3pt]
    Multi-object grasping & 360 & 13/30 (43.3\%) & 26/30 (86.7\%) \tabularnewline[3pt]
    Bookmark-aware page turning & 93 & 19/30 (63.3\%) & 24/30 (80.0\%) \tabularnewline
    \noalign{\hrule height 0.85pt}
  \end{tabular*}
\end{table}

\begin{table}
  \renewcommand{\baselinestretch}{1.12}\small\selectfont
  \centering
  \setlength{\abovecaptionskip}{0pt}
  \setlength{\belowcaptionskip}{4pt}
  \caption{\textbf{Adaptive grasping success rates with increasing demonstrations and online adaptation.}
    We evaluated each condition over 30 trials (\textbf{Fig.~\ref{fig:experiment}B}). For the final condition, we adapted the policy trained on 100 demonstrations using 23 additional online interaction clips.}
  \label{tab:supp-adaptive-success}
  \setlength{\tabcolsep}{3pt}
  \renewcommand{\arraystretch}{1.20}
  \begin{tabular*}{\linewidth}{@{\extracolsep{\fill}}cccc@{}}
    \noalign{\hrule height 0.85pt}
    \textbf{Demonstrations} & \textbf{Online RL clips} & \textbf{Successes/trials} & \textbf{Success rate (\%)} \tabularnewline
    \hline
    0 & 0 & 0/30 & 0.0 \tabularnewline[3pt]
    10 & 0 & 15/30 & 50.0 \tabularnewline[3pt]
    50 & 0 & 23/30 & 76.7 \tabularnewline[3pt]
    100 & 0 & 25/30 & 83.3 \tabularnewline[3pt]
    100 & 23 & 30/30 & 100.0 \tabularnewline
    \noalign{\hrule height 0.85pt}
  \end{tabular*}
\end{table}
\endgroup

\clearpage %

\paragraph{Movie S1.}
\textbf{Overview of \methodname{} and its real-world manipulation capabilities.}
The opening montage showcases four task categories performed with the same five-fingered pneumatic soft hand: adaptive grasping, ingredient rinsing, bookmark-aware page turning and human--robot interaction. The subsequent demonstrations highlight adaptive grasping across diverse objects, online adaptation to six new environments, robustness to object perturbation and zero-shot generalization to unseen objects, bookmarks and ingredients. The movie further demonstrates long-horizon manipulation involving dynamic interaction with water, delicate object handling and close physical interaction with humans. The concluding comparison summarizes the performance
gains achieved through online RL across the three quantitative tasks. White check marks indicate task completion. The bar charts report success rates over 30 trials per policy and condition. Light blue denotes $\pi_{0.5}$ after supervised fine-tuning and dark blue denotes \methodname{}. Arrows indicate gains in percentage points. Speed multipliers are relative to real time.

\paragraph{Movie S2.}
\textbf{\methodname{} adapts its grasp to both seen and unseen objects.} In the in-distribution environment, the robot grasps objects of varying shapes, sizes and materials and places them in a designated basket. Object positions are randomized within a $40\,\mathrm{cm}\times30\,\mathrm{cm}$ area on the tabletop. The robot selects a two-finger pinch, a three-finger pinch or an enveloping grasp. Passive finger compliance allows the hand to conform to local object contours during closure. The 30 trials include 15 objects seen during training and 15 held out from both demonstration collection and online RL.

\paragraph{Movie S3.}
\textbf{Online adaptation enables reliable grasping in six new environments.} The six environments include black, pink and yellow grids, grey and dotted cloths, and an uneven surface. In each environment, online RL starts from the same SFT checkpoint. Each panel first shows the 15 seen objects and then the 15 held-out objects. After adaptation, \methodname{} completes all 30 trials in each environment (180/180 overall).

\paragraph{Movie S4.}
\textbf{\methodname{} demonstrates robust grasping under physical perturbations.} In each trial, an operator shifts the orange away from the intended grasp point as the hand approaches. The robot adjusts its trajectory to grasp the displaced orange and transfer it to the basket. Across the full evaluation, \methodname{} achieves a grasping success rate of 93.3\% (28/30).

\paragraph{Movie S5.}
\textbf{\methodname{} performs three-stage bookmark-aware page turning.} The sequence comprises cover opening, bookmark removal and single-page turning. The robot hooks its fingertips beneath the narrow edge of the black cover and opens the book flat to reveal the bookmark. With the other fingers curled towards the palm, the robot places its index fingertip on the bookmark. As the hand draws back, the index finger curls slightly and slides the bookmark off the page. The robot then
sweeps its fingertips across the top page to separate and turn a single sheet while leaving the underlying pages undisturbed.
\methodname{} completes the full sequence in all 30 trials.

\paragraph{Movie S6.}
\textbf{\methodname{} achieves zero-shot generalization to unseen bookmarks.} 
The $5\times6$ grid shows trials with 30 different bookmarks, including one used during training and 29 previously unseen bookmarks. \methodname{} successfully completes the three-stage sequence with all 29 unseen bookmarks without further adaptation.

\paragraph{Movie S7.}
\textbf{\methodname{} performs four-stage ingredient rinsing.}
The robot turns on the hinged tap to add water to the basin and
then shuts it off. The robot then lowers its soft hand into the water. It rhythmically flexes and extends four fingers, generating water currents that agitate and redistribute the rice grains. The robot presses down on one side of the basin, tilting it to pour off the rinse water while keeping the rice inside. Across the full evaluation, \methodname{} achieves a success rate of 93.3\% (28/30).

\paragraph{Movie S8.}
\textbf{\methodname{} achieves zero-shot generalization to four unseen ingredient categories.} Trained exclusively on rice, the ingredient-rinsing policy generalizes to mushrooms, cherry tomatoes, blueberries and beans without further adaptation.

\paragraph{Movie S9.}
\textbf{\methodname{} performs the birthday celebration task.}
The robot aligns the party hat above the participant's head and gently lowers it into place. It then opens its fingers and withdraws the hand without disturbing the hat. The robot picks up a small amount of cream from the cake with its index fingertip and gently dabs it onto the tip of the participant's nose.

\paragraph{Movie S10.}
\textbf{\methodname{} coordinates hand orientation and timing during a human--robot handshake.} The greeting comprises open-hand contact and a fist bump. The robot and the participant first make palm-to-palm contact, then rotate their hands for back-of-hand contact. To complete the greeting, both curl their fingers into fists and gently bump
knuckles.

\suppdata{data:raw}
\textbf{Raw three-dimensional fingertip positions of the soft robotic hand.}
This dataset contains 851,315 fingertip measurements acquired using an optical motion capture system.
The three column groups, \textit{Thumb\_Active}, \textit{Four fingers\_Active} and \textit{Four fingers\_Passive}, contain 169,589 thumb positions, 653,582 positions within the active workspace of the four fingers and 28,144 positions representing additional passive reach, respectively.
Within each group, \textit{X\_mm}, \textit{Y\_mm} and \textit{Z\_mm} represent the original Cartesian coordinates in millimeters.
These measurements were used to reconstruct the fingertip workspace shown in \textbf{Fig.~\ref{fig:hardware}B}.

\suppdata{data:workspace}
\textbf{Reconstructed fingertip workspace of the soft robotic hand.}
This dataset contains 48,909 representative fingertip positions derived from \textbf{data~\ref{data:raw}} through trajectory filtering, spatial outlier removal and voxel averaging.
\textit{Thumb\_Active} represents the active workspace of the thumb.
\textit{Four fingers\_Active} represents the active workspace of the index, middle, ring and little fingers.
\textit{Four fingers\_Passive} represents the additional workspace accessible through passive displacement of these four fingers.
Within each group, \textit{X\_mm}, \textit{Y\_mm} and \textit{Z\_mm} represent the mean Cartesian coordinates of measurements within each occupied 0.8-mm cubic voxel, expressed in millimeters.
The reconstructed fingertip workspace is shown in \textbf{Fig.~\ref{fig:hardware}B}.

\suppdata{data:force}
\textbf{Active output force and fingertip blocked force of soft fingers at different input pressures.}
Active output force and fingertip blocked force of the soft fingers are measured for three soft fingers at six input pressures (0, 100, 150, 200, 250 and 300 kPa). The dataset includes the test type, input pressure (kPa) and force output (N) of each finger.
The corresponding force measurements are shown in \textbf{Fig.~\ref{fig:hardware}, F and G}.

\suppdata{data:ratings}
\textbf{User ratings of joint-by-joint and primitive-based demonstration collection methods.}
This dataset contains questionnaire responses from 10 participants,
with each row representing one participant. For each of eight criteria,
participants select joint-by-joint control (1), primitive-based control
(2) or no difference (3) and independently rate each interface on a
five-point scale (1--5). Higher scores indicate more favourable
evaluations. The dataset also includes prior data collection experience
and the total score across all 16 ratings. The rating distributions
are shown in \textbf{Fig.~3E}.

\suppdata{data:time}
\textbf{Demonstration times and object slips under joint-by-joint and primitive-based control.}
This dataset contains measurements from 10 participants performing
three tasks with both control interfaces. Each row reports execution
times for three trials and their mean. Total demonstration time
includes the mean execution time, one-time preparation time and,
for joint-by-joint control only, calibration time (\textbf{Fig.~3C}).
All times are expressed in seconds. Object slips are recorded by
task stage and summed across participants (\textbf{Fig.~3D}).

\end{document}